\documentclass{article}

\usepackage[utf8]{inputenc}
\usepackage[T1]{fontenc}
\usepackage{microtype}
\usepackage{graphicx}
\usepackage{booktabs}
\usepackage{longtable}
\usepackage{hyperref}

\usepackage{preprint}
\renewcommand{\preprintdate}{December 21, 2026}

\usepackage{url}
\usepackage{xurl}
\usepackage{tikz}
\usetikzlibrary{positioning}
\usepackage{pgfplots}
\pgfplotsset{compat=1.17}
\usepackage{array}
\usepackage{amsfonts}
\usepackage{amsmath}
\usepackage{amssymb}
\usepackage{amsthm}
\usepackage{nicefrac}
\usepackage{xcolor}

\newtheorem{assumption}{Assumption}

\newtheorem{proposition}{Proposition}
\newtheorem{lemma}{Lemma}
\newtheorem{theorem}{Theorem}
\newtheorem{corollary}{Corollary}

\theoremstyle{remark}
\newtheorem{remark}{Remark}
\newtheorem{example}{Example}

\newcommand{\xs}{x^{\star}}
\newcommand{\logit}{\operatorname{logit}}
\newcommand{\lean}[1]{\texttt{\small #1}}

\preprinttitlerunning{Verification Loops in Agentic Workflows}

\begin{document}
\raggedbottom

\twocolumn[
  \preprinttitle{Verification Loops in Agentic Workflows:\\
    When They Help, When They Hurt, and Where to Place Them}

  \preprintsetsymbol{equal}{*}

  \begin{preprintauthorlist}
    \preprintauthor{Nhan Pham}{equal,jpmc}
    \preprintauthor{Harikrishna Sivvala}{equal,jpmc}
    \preprintauthor{Manisha Verma}{jpmc}
    \preprintauthor{Biswa Sengupta}{jpmc}
  \end{preprintauthorlist}

  \preprintaffiliation{jpmc}{JPMorgan Chase \& Co}

  \preprintcorrespondingauthor{Nhan Pham}{nhan.pham@jpmorgan.com}
  \preprintcorrespondingauthor{Harikrishna Sivvala}{harikrishna.sivvala@jpmorgan.com}
  \preprintcorrespondingauthor{Manisha Verma}{manisha.v@jpmorgan.com}
  \preprintcorrespondingauthor{Biswa Sengupta}{biswa.sengupta@jpmorgan.com}

  \preprintkeywords{LLM agents, multi-agent pipelines, verifier-gated loops, Markov chains, Lean}

  \vskip 0.3in
]

\printAffiliationsAndNotice{\preprintEqualContribution}

\begin{abstract}
  Verifier-gated loops can repair errors or damage correct work in agentic
  workflows. We establish conditions under which locally non-harmful loops
  jointly preserve final accuracy relative to one-pass execution, under binary
  correctness and stated dependence assumptions. In chains with fixed conditional
  mechanisms and input-independent loop rates, isolated local non-harm checks
  suffice when downstream steps are at least as accurate on correct inputs as on
  wrong ones. For general directed acyclic graphs (DAGs), our guarantee requires
  non-harm for every parent-correctness configuration. Counterexamples show how
  local improvements can be reversed downstream and why pooled checks across task
  types can fail. We analyze fixed-round loops and stopping at first acceptance,
  and derive criteria for loop placement, verifier quality, and certification from
  finite data. Lean~4 with Mathlib checks central results under these assumptions;
  written extensions are identified separately. Exploratory experiments on Grade School Math 8K (GSM8K)
  found equal observed accuracy across four policies and the lowest realized cost
  for one-pass generation. A controlled tool-call study compares checking and
  repair policies across several settings with injected errors.
\end{abstract}

\begingroup
\scriptsize\itshape
\noindent Disclaimer: This paper was prepared for informational
  purposes by the Forward Deployed Experts group of JPMorgan Chase and its affiliates
  (``JPMC'') and is not a product of the Research Department of JP Morgan. JP
  Morgan makes no representation, warranty or undertaking whatsoever and
  disclaims all liability for the completeness, accuracy or reliability of the
  information contained herein. This document is not intended as investment
  research or investment advice, or a recommendation, offer or solicitation for
  the purchase or sale of any security, financial instrument, financial product
  or service, or to be used in any way for evaluating the merits of participating
  in any transaction, and shall not constitute a solicitation under any
  jurisdiction or to any person, if such solicitation under such jurisdiction or
  to such person would be unlawful. \textcopyright{}~2026\par
\endgroup

\section{Introduction}
\label{sec:intro}

An \emph{agentic workflow} is a task-solving program that coordinates
large language model (LLM)-based operations through explicit data dependencies
and control flow \citep{zhang2024aflow,zhuge2024gptswarm}. Each operation performs a
prescribed subtask and may use tools; it need not correspond to a distinct model
or autonomous agent. For example, a workflow can combine planning,
retrieval, reconciliation of intermediate outputs, and final-answer generation.
Our baseline executes each step once in dependency order, giving a directed
acyclic graph (DAG). We compare it with variants in which a verifier checks a
step's output and controls whether the step is repeated; an agentic workflow
need not itself be acyclic. Repetition offers another opportunity to correct an
error, but every round adds model calls and latency, and the extra attempts are
not reliably helpful. Without a strong
external signal, models often fail to improve their own answers and can turn
correct answers into wrong ones \citep{huang2024cannot,stechly2024self}.
Sampling several answers and voting can also outperform iterative refinement in
reported call-budget comparisons \citep{liu2026selfcorrection}. These observations
motivate a quantitative question: when does adding a local repair loop improve
the accuracy of the workflow's final output?

For a single loop, treating each round as a transition between a correct and a
wrong state gives a closed form for accuracy
after $t$ rounds, a threshold on the rate at which a round introduces new errors,
and optimal stopping rules
\citep{yang2025probabilistic,liu2026selfcorrection,wang2026markovscale}.
Separating the verifier's errors from the repairer's yields stopping rules that
account for a noisy verifier \citep{wu2026verify}.

A loop can improve one step without improving the final answer. In a multi-step
workflow, it changes the inputs of downstream steps, which may preserve, reduce
or reverse the local gain. Several loops also interact: an upstream improvement
can leave less room for a later loop to help, and a later loop can reduce an
earlier loop's effect. Task types add another source of variation: a loop can help
one type and hurt another, while a dataset average hides the difference.
The central question is when local repair guarantees hold for the workflow as a
whole. We call a loop \emph{non-harmful} when it preserves or improves accuracy
relative to the corresponding one-pass baseline.

Work on multi-agent pipelines measures how errors spread
\citep{singh2026snowball,xie2026spark} or proves termination and cost bounds
\citep{wei2026sgh,bhardwaj2026bounded,dantas2025bound}, while other systems
select verification sites using fault-injection studies
\citep{ro2025sherlock,qian2026dyserve}. We ask how a loop's fix, break and verifier
rates combine with downstream behavior to determine the change in final
accuracy. Formal verification provides a complementary perspective:
\citet{wang2026lean4agent} check workflow structure, semantic contracts and
execution trajectories, assuming local LLM correctness in their static semantic
layer. We compare the final accuracy of the looped workflow with its one-pass
baseline under assumptions about how correctness propagates between steps.

\paragraph{Research questions.} We organize the theoretical analysis around three
questions under the model and assumptions in Section~\ref{sec:model}.
\begin{enumerate}
  \item When do verifier-gated loops improve or preserve final accuracy,
  individually and in combination? (Section~\ref{sec:guarantees})

  \item How does task heterogeneity affect isolated loop tests and pooled
  predictions, and how sensitive are the guarantees to small errors in model
  probabilities?
  (Section~\ref{sec:heterogeneity})

  \item How should fixed-round loops be placed and budgeted in chains, what
  verifier quality is required, and when can non-harm be certified from finite
  data? (Section~\ref{sec:design})
\end{enumerate}

\begin{figure*}[t]
  \centering
  \begin{tikzpicture}[
      node distance=0.9cm,
      stepbox/.style={draw, rounded corners, minimum width=2.3cm, minimum height=0.9cm, align=center},
      lab/.style={font=\small}]
    \node[stepbox] (s1) {Step 1};
    \node[stepbox, right=of s1] (s2) {Step 2};
    \node[stepbox, right=of s2] (s3) {Step 3};
    \node[stepbox, right=of s3] (s4) {Step 4};
    \draw[->] (s1) -- (s2);
    \draw[->] (s2) -- (s3);
    \draw[->] (s3) -- (s4);
    \path[->] (s2) edge[loop above, min distance=12mm] (s2);
    \path[->] (s4) edge[loop above, min distance=12mm] (s4);
    \node[lab, below=0.15cm of s1] {$h_1$};
    \node[lab, below=0.15cm of s2] {$L_2\circ h_2$};
    \node[lab, below=0.15cm of s3] {$h_3$};
    \node[lab, below=0.15cm of s4] {$L_4\circ h_4$};
  \end{tikzpicture}
  \caption{Schematic chain with verifier-gated loops at steps 2 and 4.}
  \label{fig:overview}
\end{figure*}
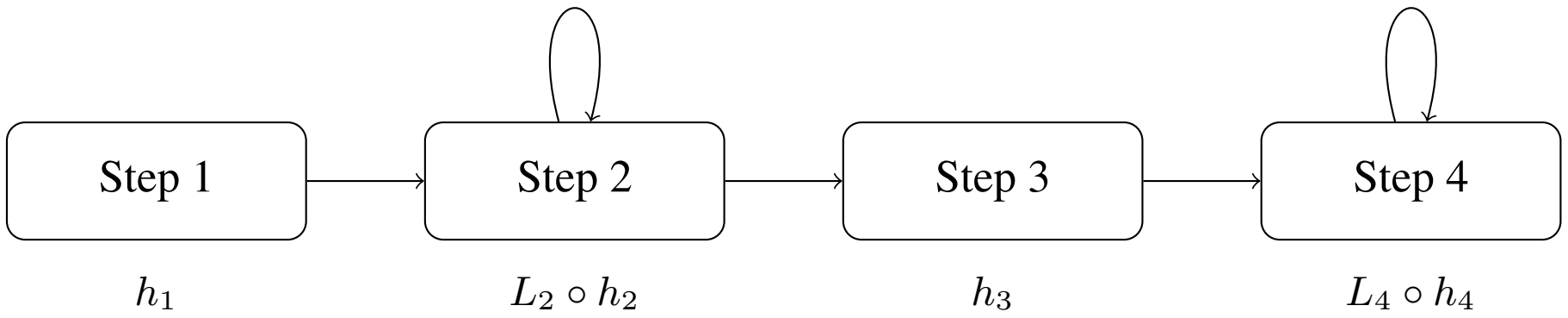

\paragraph{Approach.} Under binary correctness and the stated dependence
assumptions, each step and loop in a chain acts on the probability of being
correct as an affine map. A step maps its input accuracy $x$ to $s x + w$,
where $w$ is its accuracy on a wrong input and the slope $s$ is how much better it
does on a correct one. A homogeneous gated loop run for $k$ rounds maps $x$ to
$\xs + (x - \xs)\lambda^k$, where $\xs$ is the loop's fixed-point accuracy and
$\lambda$ is the factor by which each round scales the gap to that fixed point;
Section~\ref{sec:model} defines both quantities in terms of the refiner's and
verifier's error rates. End-to-end accuracy in a chain is the composition of
these maps. For a single added loop at step $i$, its final-accuracy gain is its
local gain multiplied by the slopes of every later step. This link between local
gain and downstream effect connects the composition guarantees to placement.
It has three consequences. First, within one task type, isolated local
non-harm checks suffice in a chain when conditional step mechanisms stay fixed,
loop rates are input-independent, and downstream slopes are nonnegative.
They guarantee accuracy at least as high as the one-pass baseline, not that
each additional loop remains beneficial after others are added. Second, a loop
that helps at its own step can lower final accuracy when the product of later
slopes is negative. This can happen when a later step rewrites its input so
aggressively that it fixes wrong inputs more often than it keeps correct ones;
a single-loop analysis cannot see this. Third, the product of later slopes and
loop factors determines a step's importance and gives a placement rule that
accounts for how loops interact (Figure~\ref{fig:overview}).

The later sections show how the checks change when these conditions change.
Input-dependent loops need checks of their resulting kernels; shared-ancestor
DAGs need conditional checks. Pooled isolated tests can fail, and pooled slope
predictions can be optimistic under the orderings in Theorem~\ref{thm:bias}(c).
Our counterexamples show when isolated checks are not enough.

\paragraph{Contributions.}
To our knowledge, this work provides the first \textbf{baseline-relative
composition guarantees for multiple fallible verifier-gated repair loops in
dependent agentic workflows}. Under explicit probabilistic assumptions, we prove
when isolated local non-harm checks suffice for joint final-accuracy preservation.
We construct counterexamples showing why marginal checks in shared-ancestor DAGs
and pooled checks across hidden task types can fail. These results lead to
loop-placement and verifier-quality criteria. Specifically:
\begin{itemize}
  \item We establish when individually non-harmful loops \textbf{jointly preserve baseline accuracy}:
  fixed conditional mechanisms, input-independent loop rates and nonnegative
  downstream slopes suffice in chains, while our general-DAG
  guarantee requires conditional non-harm for every input configuration. An exact
  counterexample shows why an average condition is insufficient
  (Section~\ref{sec:guarantees}).

  \item We extend composition guarantees to loops that \textbf{stop at the first
  acceptance}, deriving their exact accuracy and conditions for improvement rather
  than treating them as fixed-round loops
  (Sections~\ref{sec:acceptance-stopping} and~\ref{sec:loop-extensions}).

  \item We show how \textbf{hidden task types} invalidate pooled isolated tests and bias
  predictions, with optimism under stated shared-difficulty conditions. Mixture
  bounds and type-based routing characterize how loop budgets can respond to this
  heterogeneity
  (Section~\ref{sec:heterogeneity}).

  \item We derive \textbf{loop-placement criteria} and \textbf{verifier-quality requirements} from
  node importance, including finite-data certificates. Under an additional
  condition, placement has diminishing returns; we verify the standard exact
  unit-cost greedy bound and separately cite more general allocation algorithms
  (Section~\ref{sec:design}).

  \item A \textbf{Lean/Mathlib artifact} verifies core results across
  Sections~\ref{sec:guarantees}--\ref{sec:design} under their stated assumptions.
  Appendix~\ref{app:lean-coverage} documents verification coverage, distinguishing
  machine-checked statements from written derivations and externally cited guarantees.

  \item Exploratory studies of generated tasks, GSM8K and synthetic tool calls
  measure checking's \textbf{benefits, damage and realized cost}, providing empirical
  context for the conditional theory (Section~\ref{sec:experiments}).
\end{itemize}

\paragraph{Empirical scope.} The experiments cover generated tasks, studies that
give policies the same starting answers, check placement, and a reserved GSM8K
evaluation. A separate controlled tool-call study uses synthetic tasks
and injected faults applied to shared model responses. It is a stress test of
specified generation, checking and revision mechanisms, not an isolated estimate
of feedback's causal benefit. These are exploratory evaluations: ceilings, small samples,
and unmatched realized costs limit what can be concluded, as detailed for each
design in Section~\ref{sec:experiments}.

\section{Related work}
\label{sec:related}

\paragraph{Markov models of self-correction.}
Repeated self-correction can be modeled as a two-state Markov chain over correct
and wrong answers. \citet{yang2025probabilistic} derive the closed form
$\mathrm{Acc}_t = \mathrm{Upp} - \lambda^t(\mathrm{Upp} - \mathrm{Acc}_0)$, in which
accuracy approaches an upper bound geometrically (they write the rate as
$\alpha$). \citet{liu2026selfcorrection} obtain the diagnostic condition that the
error-correction/error-introduction ratio exceed $\mathrm{Acc}/(1-\mathrm{Acc})$.
Their GSM8K comparison favors self-consistency over refinement at three reported
API calls, without matching tokens or runtime. \citet{wang2026markovscale} derive
stopping rules from dataset-level rates. For DeepSeek-R1-Distill-Qwen-7B,
\citet{wang2026markovscale} report a mean absolute error of 2.88 percentage points
in predicting convergence accuracy across five benchmarks. This supports that
approximation in the evaluated setting; constant rates for other models and
rounds require separate checks. \citet{liu2025deep} give an absorbing
verification/refinement model whose limit is a special case of
Proposition~\ref{prop:stopaccept}(b) for an initially wrong answer.
We use this established fixed-round model as the basis for workflow composition
(Section~\ref{sec:background}); an earlier one-step correctness decomposition
appears in \citet[Eq.~(5)]{yang2024confidence}. \citet{reitich2026correction} measures
correction and corruption with paired audits and shows that pooled rates
mispredict when the task-group mix changes. The empirical composition test
checks a consequence of correctness sufficiency (A1); aggregate agreement alone
cannot establish A1 because discrepancies can cancel.

\paragraph{Imperfect verifiers.}
\citet{wu2026verify} separate verifier errors from repairer fix and damage rates,
update a per-task correctness belief from verification votes, and stop when the
expected gain falls below a threshold. Their belief boundary equals $\xs$ without
a verifier, and substituting effective rates recovers our one-step increment.
Their history-dependent stopping policy and our fixed-round objective remain
distinct. Their population model concerns one candidate repaired every round;
Proposition~\ref{prop:stopaccept} separately describes stopping at first acceptance.
\citet[App.~C]{stroebl2024limits} analyze resampling with imperfect checks and
conditionally independent attempts within easy and hard task types. Our
regeneration can depend on the current answer and can break a correct one.
\citet{dorner2025roc} relate parallel selection and rejection-sampling accuracy
to the verifier's ROC curve; \citet{khalaf2025inference} tune selection operating
points. \citet{yu2025limits} filter sequential generations at a fixed threshold.
False acceptances bound resampling gains \citep{stroebl2024limits}, while
\citet{song2025mind} link self-improvement to the generation-verification gap.
The feedback source also matters: \citet{stechly2024self} use sound external
checks, \citet{huang2024cannot} compare intrinsic correction with oracle feedback,
and \citet{zhang2024small} use strong but fallible model verifiers.

\paragraph{Allocating test-time compute.}
\citet{chen2024more} show that the accuracy of voting systems can first rise and
then fall as calls are added. They explain this through a mixture of easy queries
that gain from more calls and hard queries that lose. \citet{snell2024scaling}
choose sequential-revision and parallel-sampling budgets per difficulty bin.
\citet{bilal2026arr} switch to fresh samples when the complete solution token
sequence stops changing, and \citet{gema2025inverse} report tasks harmed by more
reasoning. Our mixture result applies the easy/hard mechanism to sequential
gated loops (Section~\ref{sec:mixture}). These studies allocate inference for
individual queries rather than compose loops over a dependency graph.

\paragraph{Error propagation in multi-agent pipelines.}
\citet{singh2026snowball} model injected-error propagation in a four-agent
pipeline and find that intermediate checks reduce surviving errors. Their gates
pass annotated corrections downstream rather than trigger stage regeneration.
\citet{xie2026spark} model message-graph cascades and evaluate blocking, rewriting
and capped resubmission. \citet{tran2026trace} relate local transition perturbations
in absorbing Markov models to end-to-end reliability, providing context for our
robustness analysis. \citet{cemri2025why} supply a failure taxonomy, while
\citet{zhang2025which} attribute failures to agents and decisive steps.
\citet{kotte2026pasc} gives joint conformal coverage of pipeline prediction sets.
\citet{choi2025debate} prove a martingale for individual correctness beliefs under
a Bayesian count-update model and a neighbor-averaging condition. These results
concern prediction coverage and belief dynamics, respectively, rather than our
comparison of final-output accuracy.

\paragraph{Guarantees for agent graphs.}
\citet{wei2026sgh} proves termination for a DAG scheduler and bounds the probability
that all node outputs are correct conditional on completed execution and
independent validators. This event differs from our final-output correctness.
\citet{bhardwaj2026bounded} allow a downstream failure to re-run a finished
upstream node, prove termination and closed-form attempt bounds, and measure the
false-accept rates of gates with mutated outputs. \citet{dantas2025bound} model a
four-stage LLM-verifier pipeline as an absorbing chain and bound its expected
number of iterations. These results concern termination, cost and soundness.
\citet{wang2026lean4agent} verify workflow structure, semantic contracts and
trajectories in Lean~4, assuming local LLM correctness in the static semantic
layer.
\citet{koohestani2025agentguard} and \citet{koohestani2026tricegar} learn a Markov
decision process of an agent from its traces and model-check quantitative
properties in that abstraction. \citet{koomullil2026proof} gives perturbation
certificates with a compiled two-layer lemma and a specified arbitrary-layer
extension. Our formalization instead checks comparisons of looped and one-pass
accuracy under probabilistic assumptions.

\paragraph{Inspection allocation and reliability theory.}
Qualitative probabilistic networks encode monotone probabilistic influences;
graphical reduction chains influence signs by multiplication and combines paths
by sign addition \citep{wellman1990graphical}. These classical sign-propagation
and stochastic-order tools underpin our composition analysis.
\citet{eppen1974inspection} use dynamic programming for inspection
placement in multistage production with imperfect inspection, studying expected
total cost. Inspection placement in production lines \citep{raz1986survey},
component importance, coherent systems and association of random variables
\citep{barlow1975statistical,esary1967association} are standard tools for systems
of unreliable parts. Sherlock \citep{ro2025sherlock} uses counterfactual fault
injection to choose verification sites and observes downstream correction and
harm from misplaced checks. \citet{qian2026dyserve} jointly choose models,
verifiers and refinement policies using task type and position. We model
downstream correction and harm through fix/break rates and correctness kernels.

\paragraph{Positioning.}
MetaGPT and DSPy Assertions report accuracy gains from test-and-retry and
assert-and-backtrack loops \citep{hong2023metagpt,singhvi2023dspy}, and
\citet{ro2025sherlock} report gains from verifying selected nodes in case-by-case
comparisons. We establish conditions under which several verifier-gated loops
jointly preserve final accuracy relative to one-pass execution. Our
counterexamples distinguish sufficient isolated checks in chains from misleading
marginal checks in shared-ancestor DAGs and pooled checks across hidden task
types. The single-loop formulas, sign algebra, stochastic-order tools and generic
greedy bound build on the work above. We use them to connect loop interactions
and stopping rules to placement and verifier-quality decisions, under explicit
probabilistic assumptions. Appendix~\ref{app:lean-coverage} details the
verification coverage.

\section{Model and assumptions}
\label{sec:model}

\begin{table*}[!t]
\caption{Summary of recurring notation.}
\label{tab:notation}
\centering
\small
\renewcommand{\arraystretch}{1.15}
\setlength{\tabcolsep}{6pt}
\begin{tabular}{@{}>{\centering\arraybackslash}p{3.0cm}>{\raggedright\arraybackslash}p{12.8cm}@{}}
  \toprule
  Symbol & \multicolumn{1}{c@{}}{Meaning} \\
  \midrule
  \multicolumn{2}{c}{\textbf{Workflow and correctness}} \\
  \addlinespace[3pt]
  $G=(V,E),n$ & dependency DAG, node and edge sets, and designated output node \\
  $\mathrm{pa}(v),c$ & parents of node $v$ and a parent-correctness configuration \\
  $C_v$ & correctness indicator of node $v$ \\
  $h_v(c),s_v$ & node correctness probability given $c$; in a chain, $s_v=h_v(1)-h_v(0)$ \\
  $\mathcal{A}$ & final-output accuracy $P(C_n=1)$ \\
  \addlinespace[6pt]
  \multicolumn{2}{c}{\textbf{Refinement and verification}} \\
  \addlinespace[3pt]
  $C,\widehat C$ & current and candidate correctness indicators \\
  $\mathsf{V}$ & verifier verdict: $1$ for accept, $0$ for reject \\
  $x_k,x_0$ & accuracy after $k$ rounds and before the loop, respectively \\
  \multicolumn{2}{@{}c@{}}{%
    \begin{tabular}{@{}>{\centering\arraybackslash}p{1.0cm}>{\centering\arraybackslash}p{7.1cm}>{\centering\arraybackslash}p{7.1cm}@{}}
      Rate & Candidate gating & Verify-then-regenerate \\
      $p$ & $P(\widehat C=1\mid C=0)$ & $P(\widehat C=1\mid C=0,\mathsf{V}=0)$ \\
      $q$ & $P(\widehat C=0\mid C=1)$ & $P(\widehat C=0\mid C=1,\mathsf{V}=0)$ \\
      $a$ & $P(\mathsf{V}=1\mid C=0,\widehat C=1)$ & $P(\mathsf{V}=0\mid C=0)$ \\
      $b$ & $P(\mathsf{V}=1\mid C=1,\widehat C=0)$ & $P(\mathsf{V}=0\mid C=1)$
    \end{tabular}} \\
  $pa,qb$ & effective wrong-to-correct and correct-to-wrong transition probabilities \\
  $\lambda$ & round factor $1-pa-qb$ \\
  $\xs$ & fixed-point accuracy $pa/(pa+qb)$, defined when $pa+qb>0$ \\
  \addlinespace[6pt]
  \multicolumn{2}{c}{\textbf{Composition and placement}} \\
  \addlinespace[3pt]
  $S,k_v$ & set of looped nodes and round budget at node $v$ \\
  $g_v,L_v$ & node and fixed-round loop accuracy maps in a chain \\
  $x_v^\emptyset$ & node $v$'s accuracy in the one-pass baseline \\
  $\mathcal{A}^\emptyset,\mathcal{A}^S$ & final accuracy without loops and with loops at $S$ \\
  $I_v$ & downstream importance: final-accuracy change per unit change at node $v$ \\
  \bottomrule
\end{tabular}
\end{table*}

The model connects three quantities: a step's accuracy given its inputs, a loop's
ability to repair or damage that step's output, and the accuracy of the workflow's
final answer. We define each in turn, then state the assumptions under which they
can be combined. Throughout, non-harm means preserving accuracy relative to the
one-pass baseline being compared.

For a task drawn from a distribution $\mu$, every statement below holds for a fixed
task or task type and is then averaged over $\mu$. We represent the baseline
computation of an agentic workflow by a DAG $G=(V,E)$ with nodes $1,\dots,n$
numbered in topological order. A node represents a computational step, and an edge
$(u,v)\in E$ indicates that step $v$ uses the output of step $u$; this is the
operation-level graph abstraction used by \citet{zhuge2024gptswarm}.
The graph specifies dependencies, not distinct agent identities, and we take node
$n$ as the designated output node. We compare this baseline with variants that
repeat selected nodes or segments under verifier control, while retaining $G$ as
the graph of dependencies between the resulting outputs. Each node $v$ has a
correctness indicator $C_v\in\{0,1\}$, judged against a gold intermediate answer or
a rubric for what the next step needs, and final-output accuracy is $\mathcal{A}=P(C_n=1)$.
Table~\ref{tab:notation} collects the recurring notation used throughout the
analysis; result-specific symbols are defined where they are used.

\paragraph{Node kernels.} Let $\mathrm{pa}(v)$ denote the parents of node $v$.
We describe the node's accuracy conditional on their correctness by the kernel
\begin{equation}
  h_v(c)=P(C_v=1\mid C_{\mathrm{pa}(v)}=c),
  \label{eq:node-kernel}
\end{equation}
where $c\in\{0,1\}^{|\mathrm{pa}(v)|}$ is a parent-correctness configuration.
The kernels specify the conditional mechanisms for every configuration, including
ones with zero probability under the baseline. Unrepeated steps retain these
mechanisms when loops change the distribution of their inputs. This is part of
the comparison model, not a consequence of conditional independence alone.
For a node with one parent, $h_v(1)$ and $h_v(0)$ are its accuracy on a correct and
on a wrong input, and its \emph{propagation slope} is $s_v=h_v(1)-h_v(0)$.

\paragraph{One round of a gated loop.} From the current output, a refiner proposes
a candidate and a verifier accepts or rejects it; a rejected candidate leaves the
current answer in place.
Within one round, let $C,\widehat C\in\{0,1\}$ denote current and candidate
correctness, respectively, with $1$ meaning correct and $0$ wrong. Let
$\mathsf{V}\in\{0,1\}$ be the verifier's verdict, with $1$ meaning accept and $0$ reject.

\noindent Table~\ref{tab:notation} contrasts two rate conventions. For candidate
gating, $p,q$ are proposal fix/break rates, and $a,b$ are acceptance probabilities
on fixing/breaking proposals. For verify-then-regenerate, $a,b$ are rejection
probabilities on wrong/correct current answers, and $p,q$ are fix/break rates
conditional on rejection (Remark~\ref{rem:looptypes}).
In every other candidate-gating case correctness is unchanged. We define the round
factor and fixed-point accuracy below; the latter requires $pa+qb>0$:
\begin{equation}
  \lambda:=1-pa-qb,\qquad \xs:=\frac{pa}{pa+qb}.
  \label{eq:loop-parameters}
\end{equation}
The assumptions below specify when correctness alone determines the transitions
and when the resulting accuracy maps are nondecreasing.

\begin{assumption}[correctness sufficiency]
\label{ass:a1}
Given its parents' post-loop correctness, $C_v$ is conditionally independent of
all other non-descendants. The correctness vector thus forms a Bayesian network
on $G$.
\end{assumption}

\begin{assumption}[loop Markov property]
\label{ass:a2}
Each round's transition depends only on the current correctness; the loop's
internal randomness is independent of everything else given that state; and
$p,q,a,b$ are the same in every round.
\end{assumption}

\begin{assumption}[no oscillation]
\label{ass:a3}
$pa+qb\le 1$, so $\lambda\in[0,1]$. We also assume $pa+qb>0$; otherwise the loop is
the identity and every statement is trivial.
\end{assumption}

\begin{assumption}[monotone nodes]
\label{ass:a4}
Each $h_v$ is nondecreasing in every coordinate; for a chain, $s_v\ge 0$.
\end{assumption}

\begin{remark}[Two kinds of loop]
\label{rem:looptypes}
The loop above gates a \emph{candidate}. A second design, used by the
rejection-triggered baseline of \citet{wu2026verify}, gates the \emph{current}
answer: a rejected answer is
regenerated and replaced unconditionally. Here $\mathsf{V}$ records the verifier's
decision on the current answer. The recurrence is the same with
$a=P(\mathsf{V}=0\mid C=0)$ and $b=P(\mathsf{V}=0\mid C=1)$, so the
fixed-round results apply to both interpretations once the rates are estimated
for the loop actually run. In this interpretation, $p,q$ are regeneration rates
conditional on rejection, as defined in Section~\ref{sec:acceptance-stopping}.
Stopping at acceptance changes the process and is
analyzed separately in Proposition~\ref{prop:stopaccept}.
\end{remark}

\begin{remark}[Stopping on acceptance]
The recurrence assumes every answer is re-checked each round. Runtimes usually stop
at the first acceptance, so an accepted answer is never checked again;
Proposition~\ref{prop:stopaccept} gives the exact accuracy of that loop.
\end{remark}

\paragraph{Checking the assumptions.} A3 is a substantive no-oscillation
restriction, not a consequence of $p,q,a,b$ being probabilities. For example,
$p=q=a=b=1$ gives $\lambda=-1$ and $x_{k+1}=1-x_k$, so accuracy alternates unless
$x_0=1/2$. Both A3 and the node monotonicity required by A4 must be checked for the
workflow under study. The single-model evidence discussed in
Section~\ref{sec:related} supports A2 only in that setting. Applying A1 also requires
checking whether the correctness indicators capture the relevant dependence and
whether each node has a well-defined correct output.
Appendix~\ref{app:assumptions} summarizes failure modes and corresponding checks
in Table~\ref{tab:assumptions}.

\section{Final-accuracy guarantees}
\label{sec:guarantees}
We first connect local repair to final accuracy. We analyze a single loop with a
fixed round budget and with stopping at first acceptance, then use its output
behavior to compare looped and one-pass workflows. Chains allow isolated local
non-harm checks under stated conditions; shared-ancestor DAGs require stronger
conditional checks.
\subsection{Fixed-round single-loop dynamics}
\label{sec:background}

We begin with the established fixed-round model of self-correction
\citep{yang2025probabilistic,liu2026selfcorrection,wang2026markovscale,wu2026verify}.
We separate verifier rates $(a,b)$ from refiner rates $(p,q)$ for sensitivity
analysis and composition, then analyze stopping at first acceptance, whose
active population follows different dynamics. Lean coverage is in
Appendix~\ref{app:lean-coverage}, Table~\ref{tab:lean}; proofs are in
Appendix~\ref{app:proofs}.

\paragraph{Fixed-round dynamics.} Binary transitions map accuracy to accuracy
and compose when intermediate correctness captures all relevant information.

\begin{lemma}[Binary update]
\label{lem:binary}
If $X,Y\in\{0,1\}$ with $P(X=1)=x$, $P(Y=1\mid X=1)=\alpha$ and
$P(Y=1\mid X=0)=\beta$, then $P(Y=1)=\beta+(\alpha-\beta)x$. Consequently, binary
kernels compose as affine maps on marginals: if $Z\perp X\mid Y$, then $P(Z=1)$ is
the composition of the two affine maps applied to $x$.
\end{lemma}

Under Assumption~\ref{ass:a2}, Lemma~\ref{lem:binary} gives the recurrence and
closed form. Assumption~\ref{ass:a3} prevents oscillation and supports monotone
composition, but neither the closed form nor single-loop baseline non-harm needs it.

\begin{theorem}[Single loop]
\label{thm:single}
\label{prop:closed}
Under Assumption~\ref{ass:a2}, let $x_k$ denote accuracy after $k$ rounds,
with $p,q,a,b,x_0\in[0,1]$ and $pa+qb>0$. Then
(a) $x_{k+1}=\lambda x_k+pa$; (b) $x_k=\xs+(x_0-\xs)\lambda^k$;
(c) under Assumption~\ref{ass:a3}, $x_k$ is monotone and converges to $\xs$;
(d) $x_k\ge x_0$ for all $k$ iff $x_0\le\xs$.
\end{theorem}

Part (d) compares every budget with the original baseline, not with the preceding
round. Indeed,
\[
  x_k-x_0=(\xs-x_0)(1-\lambda^k).
\]
Valid rates give $-1\le\lambda<1$, so $1-\lambda^k\ge0$ even when $\lambda<0$.
For example, $pa=qb=1$ and $x_0=1/4$ give alternating accuracies $1/4,3/4,1/4,\dots$:
every budget preserves the baseline, but the sequence is not monotone.

\begin{remark}[A loop is one kernel]
\label{rem:loopkernel}
By Lemma~\ref{lem:binary}, $k$ rounds act as one binary kernel with
$h^{L}(1)=\xs+(1-\xs)\lambda^k$ and $h^{L}(0)=\xs(1-\lambda^k)$, whose marginal map
is $L(x)=\lambda^k x+(1-\lambda^k)\xs$, with slope $\lambda^k\in[0,1]$ under A3. In
particular, under A3 the increments of one homogeneous fixed-round loop cannot
switch from positive to negative or vice versa;
the non-monotone curves
in Sections~\ref{sec:guarantees} and~\ref{sec:heterogeneity} come from structure.
\end{remark}

Under A3 the convex-combination property lets the composition proof compare
looped accuracy with the baseline even when another loop has already changed
the starting accuracy.

\begin{lemma}[Convex combination]
\label{lem:convex}
Suppose Assumptions~\ref{ass:a2} and~\ref{ass:a3} hold. Then $L(y)$ is a convex combination
of $y$ and $\xs$. Hence if $y\ge z$ and $\xs\ge z$,
then $L(y)\ge z$.
\end{lemma}

When every additional round is charged the same cost, the fixed-round increment
in Theorem~\ref{thm:single} also determines when further rounds cease to pay for
themselves. This is a fixed-round objective, distinct from the
expected cost of an acceptance-stopping policy.

\begin{proposition}[Rounds under a per-round cost]
\label{prop:stopping}
Under Assumption~\ref{ass:a2}, let $x_0<\xs$, $\lambda\in(0,1)$ and cost $c>0$
per round. The gain of round $k+1$
is $\Delta_k=(\xs-x_0)(1-\lambda)\lambda^k$, which decreases in $k$. If $K^\star$ is
the first nonnegative index with $\Delta_{K^\star}\le c$ (all earlier gains being at least $c$),
then $K^\star$ maximizes $x_K-cK$. Solving the inequality,
$K^\star=\max\bigl(0,\lceil \ln r/\ln\lambda\rceil\bigr)$ with
$r=c/\bigl[(\xs-x_0)(1-\lambda)\bigr]$. The increment has the same algebraic form as the
one-step expected-gain comparison of \citet{wu2026verify} after substituting
effective fix and break rates; their history-dependent belief policy and this
fixed-round cost objective are distinct.
\end{proposition}

Lean verifies the discrete optimality argument; the logarithmic expression for
$K^\star$ is a written consequence of solving the increment inequality.

\subsection{Stopping at the first acceptance}
\label{sec:acceptance-stopping}
The fixed-round model checks every answer at every round. A runtime that stops
at first acceptance protects accepted answers from later changes, so it needs a
different accuracy calculation. Accepted answers now leave the
active population, so tracking total accuracy alone no longer describes the next
round. We therefore track correct and wrong answers that remain active.
Consider running the verify-then-regenerate
loop of Remark~\ref{rem:looptypes} for at most $K$ rounds: each round the
verifier judges the current answer, an accepted answer is returned, and a rejected
one is regenerated. We use the verify-then-regenerate column of
Table~\ref{tab:notation}, not its candidate-gating rates.
Here $\mathsf{V}$ records acceptance of the current answer, and
$\widehat C$ denotes the regenerated answer's correctness when $\mathsf{V}=0$. Thus
\begin{align*}
  a&=P(\mathsf{V}=0\mid C=0),\qquad b=P(\mathsf{V}=0\mid C=1),\\
  p&=P(\widehat C=1\mid C{=}0,\mathsf{V}{=}0),\, q=P(\widehat C=0\mid C{=}1,\mathsf{V}{=}0).
\end{align*}
Let $u_k$ and $w_k$ be the
probabilities that the loop is still running after $k$ rounds with a correct and
with a wrong answer ($u_0=x_0$, $w_0=1-x_0$), let $\mathcal{A}_K$ be the accuracy of the
returned answer, and let $D=(1-b)(1-a+ap)+bq(1-a)$.

\begin{proposition}[Stopping at the first acceptance]
\label{prop:stopaccept}
Under Assumption~\ref{ass:a2} for the verify-then-regenerate loop, let
$p,q,a,b,x_0\in[0,1]$ and $D>0$.
\begin{enumerate}
  \item[(a)] \emph{Per round.} $\mathcal{A}_{K+1}-\mathcal{A}_K=pa\,w_K-qb\,u_K$: the fixed-round
  increment, applied only to the answers still in the loop.
  \item[(b)] \emph{Limit.} $|\mathcal{A}_K-\mathcal{A}_\infty|\le\max(a,b)^K$, where
  \[
    \mathcal{A}_\infty=\frac{(1-b)\bigl[x_0(1-a)+pa\bigr]}{D}.
  \]
  \item[(c)] \emph{Closed form.} $e_K=\mathcal{A}_K-\mathcal{A}_\infty$ satisfies
  $e_{K+2}=\tau e_{K+1}-\delta e_K$ with $\tau=b(1-q)+a(1-p)$ and
  $\delta=ab(1-p-q)$. The roots $r_1,r_2$ of $r^2-\tau r+\delta$ are real, and
  if they differ,
  \[
    \mathcal{A}_K=\mathcal{A}_\infty+c_1r_1^K+c_2r_2^K,
  \]
  where $e_0=x_0-\mathcal{A}_\infty$ is the error before any rounds and
  $e_1=x_0+pa(1-x_0)-qbx_0-\mathcal{A}_\infty$ is the error after one round.
  The coefficients $c_1,c_2$ uniquely satisfy
  $c_1+c_2=e_0$ and $c_1r_1+c_2r_2=e_1$.
  \item[(d)] \emph{Break-even.} $\mathcal{A}_\infty\ge x_0$ if and only if
  $x_0\,qb\,(1-a)\le(1-x_0)\,pa\,(1-b)$. This is the fixed-round condition with
  the odds multiplied by $(1-b)/(1-a)$ when $a<1$, the ratio of the verifier's
  acceptance rates on correct and on wrong answers. The displayed inequality
  also covers $a=1$. If $a\ge b$, stopping at acceptance helps in
  the limit whenever the fixed-round loop does.
  \item[(e)] \emph{At most one turn.} Let $p+q\le1$. If $a\ge b$, once a round helps,
  every later round helps. If $a\le b$, once a round hurts, every later round hurts.
\end{enumerate}
\end{proposition}

The limit includes an earlier absorbing-model calculation of
\citet[Section~3.4 and Appendix~A.1]{liu2025deep}. In their stated simplified
model, $x_0=0$, $a=1-\alpha^5$, $b=1-\beta^5$, $p=Y_I^{v=0}$ and
$q=1-Y_C^{v=0}$ give their displayed limiting success fraction from part (b).
The correspondence concerns the limiting expression in that simplified model.
Our analysis additionally gives finite-budget accuracy, turning-point conditions,
and composition guarantees for dependent workflows
(Corollary~\ref{cor:stoploops}).

Stopping at acceptance changes both the limiting accuracy and the possible shape
of the accuracy curve by protecting answers the verifier accepts. With $x_0=0.9$,
$p=0.3$, $q=0.1$, $a=0.9$ and $b=0.5$, the
fixed-round loop converges down to $\xs=27/32\approx84.4\%$. The loop that stops at
acceptance loses in the first round ($\mathcal{A}_1=88.2\%$) and then climbs to
$\mathcal{A}_\infty=18/19\approx94.7\%$. Under the
additional condition $p+q\le1$ in Proposition~\ref{prop:stopaccept}(e), stopping
allows a homogeneous loop to turn once: if the verifier rejects correct answers more
often than wrong ones ($b>a$) it can help and then hurt, and if $a\ge b$ it can
only hurt first and help later. This proposition rather than
Theorem~\ref{thm:single} should be used to analyze runtimes that stop at acceptance,
including the one in our experiments.

\subsection{Chain composition}
\label{sec:composition}

Single-loop theory measures accuracy at the loop's own node, but users see only
the final output. Three things can happen between the two: the gain is scaled by
everything downstream, possibly to zero or below; a downstream node can reverse
it; and several loops can interfere. Theorem~\ref{thm:chain} handles chains and
Theorem~\ref{thm:dag} general DAGs.
The key step is to treat each loop's returned answer as the output of one binary
kernel. The loop's internal rounds then enter the workflow comparison through
its effect on correctness at that node.

\paragraph{Chains.} Consider a chain $1\to2\to\dots\to n$. Node 1 has accuracy
$x_1$, and node $j\ge2$ maps its input accuracy $x$ to $g_j(x)=h_j(0)+s_jx$
(Lemma~\ref{lem:binary}). A set $S$ of nodes carries loops; the loop at $v$ has
limit $\xs_v$, rate $\lambda_v$ and $k_v$ rounds, and map $L_v$
(Remark~\ref{rem:loopkernel}). Let $x^\emptyset_v$ be node accuracies in the plain
DAG, and $\mathcal{A}^\emptyset$, $\mathcal{A}^S$ final accuracy without and with the loops.

A1--A2 give the affine composition formula. The non-harm conclusion in part (c)
additionally
requires A3, nonnegative downstream slopes and the isolated non-harm checks.

\begin{theorem}[Chain composition]
\label{thm:chain}
Suppose Assumptions~\ref{ass:a1} and~\ref{ass:a2} hold. Then:
\begin{enumerate}
  \item[(a)] \emph{Affine structure.} $\mathcal{A}^S$ is the composition of the maps $g_j$ and
  $L_v$ in chain order; the composition is affine with slope equal to the product of
  the slopes $s_j$ and loop factors $\lambda_v^{k_v}$.
  \item[(b)] \emph{Exact gain of one loop.} If $S=\{v\}$,
  $\mathcal{A}^{\{v\}}-\mathcal{A}^\emptyset=\bigl(\prod_{m>v}s_m\bigr)\bigl(L_v(x^\emptyset_v)-x^\emptyset_v\bigr)$.
  \item[(c)] \emph{Isolated checks suffice.} Under the additional
  Assumption~\ref{ass:a3} for every loop, if
  $s_j\ge0$ for every $j>\min S$, and $x^\emptyset_v\le\xs_v$ for every $v\in S$,
  then $\mathcal{A}^S\ge \mathcal{A}^\emptyset$ for all round counts $k_v\ge0$.
  \item[(d)] \emph{Downstream reversal.} If $\prod_{m>v}s_m<0$, every loop at $v$
  that strictly raises its own node's accuracy strictly lowers final accuracy.
  \item[(e)] \emph{Non-additivity.} There are chains satisfying (c) and sets
  $S'\subset S$ with $\mathcal{A}^S<\mathcal{A}^{S'}$.
\end{enumerate}
\end{theorem}

By Theorem~\ref{thm:single}(d), the condition in (c) is exactly ``the loop at $v$
does not lower its own node's accuracy when added alone''. It uses plain-DAG
node accuracies, fixed conditional mechanisms and input-independent loop rates.
With nonnegative downstream slopes these local checks suffice to preserve the
baseline final accuracy jointly. An end-to-end non-harm check identifies the
local condition only when the downstream slope product is positive; if that
product is zero, the final output cannot reveal local harm. This guarantee does
not say that adding a loop to an already looped chain always helps.

\begin{example}[Local improvement can harm the final answer]
\label{ex:reversal}
A negative downstream slope can reverse a loop's local benefit.
Let $n=2$, $x_1=0.7$, with a loop at node 1 having $\xs=0.95$, $\lambda=0.7$, $k=3$, so
$L_1(0.7)=0.86425$; node 2 has $h_2(0)=0.8$ and $s_2=-0.2$. Then
$\mathcal{A}^\emptyset=0.66$ but $\mathcal{A}^{\{1\}}=0.62715$.
Thus improving node 1 lowers final accuracy, illustrating why downstream
monotonicity matters.
\end{example}

\begin{example}[Helpful loops can interfere]
\label{ex:interference}
Preserving the baseline does not mean each additional loop remains beneficial.
Let $x_1=0.7$, $g_2(x)=0.1+0.85x$, with loops at nodes 1 ($\xs=0.95$) and 2 ($\xs=0.80$),
both with $\lambda=0.7$ and $k=3$. Since $x^\emptyset_2=0.695\le0.80$, both loops
help in isolation, and $\mathcal{A}^\emptyset=0.695\le \mathcal{A}^{\{1,2\}}=0.81187$, as (c)
guarantees. But $\mathcal{A}^{\{1\}}=0.83461$: the upstream loop raises node 2's input above
$\xs_2$, and node 2's loop pulls accuracy back toward $\xs_2$.
Both loops together still beat the baseline, but do worse than the first loop alone.
\end{example}

\paragraph{Relation to prior work.} Using the affine structure of cascaded binary
channels, we derive baseline-relative non-harm conditions and explicit reversal
and interference examples. The product bound of \citet{wei2026sgh} concerns all node
outputs being correct conditional on completed execution, whereas our formula
concerns final-output correctness. The two bounds therefore address different
correctness events.

\begin{remark}[Input-dependent rates]
If a loop's rates depend on whether its node's input is correct (a refiner breaks
less when its inputs are good), the looped node is still a binary kernel.
Theorem~\ref{thm:chain}(a) and (c) then apply with the non-harm condition required
for both input cases, while the exact gain in Theorem~\ref{thm:chain}(b) uses the
input-specific loop maps.
An alternative sufficient condition in a chain is that every replaced node's
resulting input-to-output kernel is nondecreasing and does not lower the node's
accuracy at its baseline input distribution. Ordinary downstream nodes must
also be nondecreasing. The same baseline-relative induction applies: a higher
upstream accuracy is mapped to at least the replacement kernel's baseline value,
which is at least the original node's baseline accuracy. Marginal checks alone
do not suffice when a replacement kernel is non-monotone.
\end{remark}

\subsection{General-DAG guarantees}
\label{sec:dag-guarantees}
In a chain, the preceding result checks non-harm at each loop's baseline input
distribution. With shared ancestors, errors at different inputs of a node can be
correlated, and tracking one accuracy per node no longer suffices. We therefore
check non-harm separately for every configuration of the parents' correctness;
Example~\ref{ex:marginal} shows why an average check can fail. By A1
and A2, placing a loop on node $v$ replaces $h_v$ by $\tilde h_v=L_v\circ h_v$ and
leaves the system a Bayesian network on $G$ (Lemma~\ref{lem:looped}).

The general-DAG result compares complete correctness vectors rather than only
marginal node accuracies. This stronger conclusion follows from monotone kernels
and a non-harm condition that holds separately for every parent configuration.

\begin{theorem}[General DAGs]
\label{thm:dag}
Suppose Assumptions~\ref{ass:a1}--\ref{ass:a4} hold and every looped node satisfies the \emph{conditional non-harm
condition} $h_v(c)\le\xs_v$ for all parent configurations $c$. Then the looped
correctness vector $C^S$ stochastically dominates the plain one $C^\emptyset$. In
particular $E[f(C^S)]\ge E[f(C^\emptyset)]$ for every nondecreasing
$f:\{0,1\}^n\to\mathbb{R}$, and $\mathcal{A}^S\ge \mathcal{A}^\emptyset$.
\end{theorem}

The proof is a backward induction over the nodes in topological order. Let $V_v$ be
the expected value of $f$ given the correctness of nodes $1,\dots,v$. Then
$V_{v-1}=V_v|_{C_v=0}+h_v\cdot(V_v|_{C_v=1}-V_v|_{C_v=0})$. Under A4 every $V_v$ is
nondecreasing, so the bracket is nonnegative, and replacing $h_v$ by the larger
looped kernel can only raise $V_{v-1}$. Equivalently, the two systems can be coupled
with one shared uniform per node so that the looped system is correct wherever the
plain one is. Either way the conclusion is stronger than in
Theorem~\ref{thm:chain}: the guarantee holds for any metric that rewards more correct
nodes, such as ``all subtasks correct'' or partial credit with nonnegative weights.

We prove and formalize the theorem for binary correctness, the setting of this
paper. A general version with graded outcomes (scores instead of correct or wrong)
and stochastically monotone kernels needs the coupling argument in
measure-theoretic form; we leave it to future work.

The following counterexample demonstrates why Theorem~\ref{thm:dag} needs the
condition for every parent configuration rather than just at the node's average
accuracy as in Theorem~\ref{thm:chain}(c):

\begin{example}[A marginal check can fail]
\label{ex:marginal}
In the diamond $1\to\{2,3\}\to4$, let node 1 be correct with probability $0.3$;
nodes 2 and 3 be correct only if node 1 is, with probabilities $0.7$ and $0.9$;
and node 4 be correct with probability $0.9$ when both inputs are correct and
never otherwise. A loop at node 2 with $\xs=0.3$ and $\lambda^k=1/2$ passes the
marginal check ($P(C_2=1)=0.21\le0.3$). When node 1 is correct, the loop changes
node 2's correctness probability to $0.3+(0.7-0.3)/2=0.5$. Thus
\begin{align*}
  \mathcal{A}_{\mathrm{plain}}&=0.3\cdot0.7\cdot0.9\cdot0.9=0.1701,\\
  \mathcal{A}_{\mathrm{looped}}&=0.3\cdot0.5\cdot0.9\cdot0.9=0.1215.
\end{align*}
Final accuracy falls despite passing the marginal check.
\end{example}

The loop moves node 2's correctness from runs where node 3 is correct to runs
where it is wrong, so the conjunction at node 4 fails more often. All kernels are
monotone; only the conditional condition fails ($h_2(1)=0.7>0.3$). The conditional
condition is demanding when inputs are all correct, because a node with good inputs
often already exceeds its loop's limit. Letting a loop's rates depend on its
inputs' correctness relaxes it to $h_v(c)\le\xs_{v,c}$, which is realistic because
a refiner breaks less when its inputs are good. The theorem holds unchanged with this
condition, because its proof needs only the plain
kernels to be monotone.

\subsection{Segment loops and acceptance-stopping extensions}
\label{sec:loop-extensions}
We now ask whether the preceding composition guarantees cover loops that revise
several steps or stop at the first acceptance. The first extension treats a
segment as one node when its output is the only connection to the rest of the
graph. The second uses the binary-kernel representation of an
acceptance-stopping loop from Proposition~\ref{prop:stopaccept}.

\begin{corollary}[Loops over several nodes]
\label{cor:segment}
Let a validator check node $j$ and, on rejection, rerun nodes $i,\dots,j$, where
only node $j$ feeds the rest of the graph. Contract the segment into one node whose
kernel $h_{ij}(c)$ is the probability that node $j$ is correct given the segment's
inputs $c$. Under Assumptions~\ref{ass:a1} and~\ref{ass:a4}, the contracted system
is a Bayesian network with monotone kernels. Under Assumptions~\ref{ass:a2}
and~\ref{ass:a3} for the segment loop conditional on each input $c$,
Theorem~\ref{thm:dag} holds for metrics that see the segment only through node $j$
if $h_{ij}(c)\le\xs_{ij}(c)$ for every input configuration $c$. The segment-loop
rates may depend on $c$. In a chain the segment is affine in its input, with intercept and slope given by
Theorem~\ref{thm:chain}(a).
\end{corollary}

\begin{corollary}[Loops that stop at the first acceptance, in a pipeline]
\label{cor:stoploops}
Under Assumption~\ref{ass:a2}, give a node a loop that stops at the first acceptance with budget $K$
(Proposition~\ref{prop:stopaccept}), and let $L_K(y)$ be its output accuracy for
input accuracy $y$.
\begin{enumerate}
  \item[(a)] $L_K(y)=L_K(0)+\bigl(L_K(1)-L_K(0)\bigr)y$: the loop is one binary kernel.
  \item[(b)] If $ap+bq\le1$, $L_K$ is nondecreasing, and it maps $[0,1]$ into $[0,1]$.
  \item[(c)] Theorem~\ref{thm:chain}(c) holds with such loops if each is
  nondecreasing and helps when added alone, $L_K(x^\emptyset_v)\ge x^\emptyset_v$.
  \item[(d)] Theorem~\ref{thm:dag} holds with such loops if
  $L_K(h_v(c))\ge h_v(c)$ for every parent configuration $c$.
  \item[(e)] If $a\ge b$ and $p+q\le1$, then $L_K(y)\ge y$ for every budget $K$ if and
  only if $y\,bq\le(1-y)ap$, the fixed-round condition. When $ap+bq>0$, this
  is equivalent to $y\le ap/(ap+bq)$.
\end{enumerate}
\end{corollary}

Thus composition safety extends to acceptance-stopping loops under the
conditions of Corollary~\ref{cor:stoploops}; this does not automatically extend
the fixed-round allocation or cost formulas. One difference matters in practice:
whether a fixed-round loop helps when added
alone does not depend on its number of rounds, but for a stopping loop it can. By
(e), checking one round is enough when $p+q\le1$ and the verifier rejects wrong
answers at least as often as correct ones.

\section{Task heterogeneity and robustness}
\label{sec:heterogeneity}
We next ask how differences between task types affect these guarantees and the
predictions made from pooled measurements. Per-type guarantees can survive
averaging even when pooled isolated tests fail. We also study robustness when
actual correctness probabilities differ slightly from the model's predictions,
bounding the resulting change in final accuracy.
\subsection{Mixture dynamics and type-based routing}
\label{sec:mixture}

Benchmarks can mix task types with different loop dynamics even when the
homogeneous model applies within each type. This raises three questions: how
average accuracy changes with more rounds, whether pooled isolated checks support
a joint non-harm guarantee, and whether pooled rates predict the final-accuracy
gain correctly. We address them in that order, then bound the effect of departures
from the model. Let types
$j=1,\dots,m$ have weights $w_j>0$ summing to one and per-type parameters
$(x_{0,j},\xs_j,\lambda_j)$ satisfying A3. Aggregate accuracy is
$X_k=\sum_jw_jx_{k,j}$, and by Theorem~\ref{thm:single} its per-round change is
\begin{align*}
  \Delta X_k&=X_{k+1}-X_k=\sum_{j=1}^mc_j\lambda_j^k,\\
  c_j&=w_j(1-\lambda_j)(\xs_j-x_{0,j}).
\end{align*}

The coefficients separate types helped by additional rounds from those harmed
by them. Their signs and round factors determine how aggregate accuracy can
change direction; known types also allow separate round budgets.

\begin{theorem}[Mixtures]
\label{thm:mixture}
Under Assumptions~\ref{ass:a2} and~\ref{ass:a3} within each task type, with the
weights and parameters defined above:
\begin{enumerate}
  \item[(a)] If $x_{0,j}\le\xs_j$ for every type, $X_k$ is nondecreasing.
  \item[(b)] If the $\lambda_j$ are positive, $\Delta X_k$ changes sign at most as
  many times as the sequence $(c_j)$ ordered by $\lambda_j$, hence at most $m-1$
  times. With two types, $X_k$ is monotone or turns exactly once.
  \item[(c)] Non-monotonicity occurs (Example~\ref{ex:mixture}).
  \item[(d)] \emph{Routing.} Among policies that choose a number of rounds
  $K_j\in\{0,\dots,\bar K\}$ per type, with known types and no per-round cost, the
  optimum skips the loop ($K_j=0$) for types with $x_{0,j}>\xs_j$ and runs $\bar K$
  rounds otherwise. Remark~\ref{rem:cost-routing} treats a per-round cost.
\end{enumerate}
\end{theorem}

\begin{remark}[Routing with a per-round cost]
\label{rem:cost-routing}
Under the type-specific assumptions of Theorem~\ref{thm:mixture}, a per-round cost
$c>0$ gives the following capped routing rule. Choose $K_j=0$ when
$x_{0,j}\ge\xs_j$. Otherwise choose $K_j=\min(\bar K,K_j^\star)$, where
$K_j^\star$ is the first nonnegative index with
$(\xs_j-x_{0,j})(1-\lambda_j)\lambda_j^{K_j^\star}\le c$.
For $0<\lambda_j<1$, Proposition~\ref{prop:stopping} gives this index.
When $\lambda_j=0$, choose one round only if $\bar K\ge1$ and
$\xs_j-x_{0,j}>c$; otherwise choose zero rounds.
\end{remark}

Both the $m-1$ bound and the sharper coefficient-sign bound in part (b) are
proved in Lean. Zero coefficients are ignored when counting sign changes, and
equal round factors may be grouped by summing their coefficients; this cannot
increase the count for the original ordered list. Appendix~\ref{app:proofs}
develops a discrete Descartes-type proof, relating coefficient signs to direction
changes; classical zero-counting methods provide the broader mathematical context
\citep[Part~V]{polya1976problems}. Part (b) bounds the number
of direction changes, not the round indices at which they occur; reporting a
gain at one $k$ can therefore hide a loss at a larger $k$.

\begin{example}[Aggregate accuracy can rise then fall]
\label{ex:mixture}
Even when each task type has monotone accuracy, their average need not be
monotone: rapid improvement on one type can temporarily mask slower deterioration
on another. Consider two equal-weight types: type 1 with $x_0=0.5$, $\xs=0.9$, $\lambda=0.3$
($pa=0.63$, $qb=0.07$), and type 2 with $x_0=0.9$, $\xs=0.5$, $\lambda=0.95$
($pa=qb=0.025$). Aggregate accuracy is 70.0\% at $k=0$, 83.0\% at $k=1$, 86.6\% at
$k=3$, 82.0\% at $k=10$, 74.3\% at $k=30$ and 70.1\% at $k=100$.
Extra rounds undo earlier gains without taking this mixture below its baseline,
motivating different round budgets for different task types.
\end{example}

\paragraph{Relation to prior work.} \citet{chen2024more} explain rise-then-fall for
voting by an analogous easy/hard-mixture mechanism, \citet{reitich2026correction} shows that pooled
correction and corruption rates mispredict when the group mix changes, and
\citet{snell2024scaling} choose a strategy
per difficulty bin. Our contribution here is the closed form and sign-change bound
for gated sequential loops and its use for choosing round budgets by task type.
The following corollary replaces a known type with a classifier prediction. Its
calculation assumes the prediction and loop outcome are independent conditional
on the true type; its sign-change conclusion uses the positive
round factors required by Theorem~\ref{thm:mixture}(b).

\begin{corollary}[Routing with a noisy classifier]
\label{cor:noisyrouting}
Under Assumptions~\ref{ass:a2} and~\ref{ass:a3} within each task type, suppose a
classifier predicts type $t$ for a task of true type $j$ with probability
$\pi_{jt}$, and the policy runs $K_t$ rounds on tasks predicted as type $t$.
Assume the prediction is independent of each fixed-budget loop outcome
conditional on the true type. For the turning bound, also assume $\lambda_j>0$.
Aggregate accuracy is $\sum_t\sum_jw_j\pi_{jt}x_{K_t,j}$, one term per predicted type,
so the optimum chooses each $K_t$ to maximize the mixture curve
$\sum_jw_j\pi_{jt}x_{K,j}$ of the types predicted as $t$. By (b), that curve turns at
most $m-1$ times.
\end{corollary}

\subsection{Pooled isolated tests}
\label{sec:pooled-tests}
The results of Section~\ref{sec:guarantees} assume correctness is enough (A1)
within a task type.
Pooling can violate A1 even when it holds within each type: shared difficulty
can correlate failures across nodes, so a node's correctness carries information
about later nodes beyond what it passes on. A loop
tested on a benchmark that mixes task types is tested on the pooled population.

The distinction is between averaging valid per-type guarantees and
testing a loop only on pooled accuracy; only the former inherits the
composition guarantee without further conditions.

\begin{proposition}[Pooled checks]
\label{prop:pooled}
\begin{enumerate}
  \item[(a)] \emph{Non-harm survives averaging.} Under Assumptions~\ref{ass:a1}--\ref{ass:a3}
  within every task type and the downstream-slope and isolated non-harm conditions
  of Theorem~\ref{thm:chain}(c) for a given set of loops,
  applying those loops together does not lower final accuracy averaged over the
  same task-type weights.
  \item[(b)] \emph{Pooled checks can fail.} There exists a two-node chain with two
  equally weighted task types and a loop at each node where each loop alone
  increases pooled final accuracy relative to one-pass execution, but applying
  both lowers it below that baseline.
\end{enumerate}
\end{proposition}

\subsection{Pooled prediction bias}
\label{sec:pooled-prediction}
The previous result asks whether pooled checks establish non-harm. We now ask how
far a pooled prediction can be from the actual gain, and when it overestimates
that gain. Take a loop at node $v$ and let the rest
of the pipeline map type $j$'s accuracy at $v$ to $c_j+I_jy$ [Theorem~\ref{thm:chain}(a)].
Type $j$ has weight $w_j$, plain accuracy $z_j$ at $v$, and loop gain $\Delta_j$ at
$v$. Bars denote $w$-weighted means and $\mathrm{Cov}_w$ the weighted covariance
across types.
Here $c_j$ is a downstream intercept rather than the mixture coefficient used
above, and $I_j$ is the type-specific downstream slope given by chain composition.
These are local definitions for the following prediction result.

\begin{theorem}[Predicting from pooled rates]
\label{thm:bias}
For parts (b)--(c), assume $0<\bar z<1$, so both conditioning events have positive
probability.
\begin{enumerate}
  \item[(a)] The true gain in final accuracy is
  $\sum_jw_jI_j\Delta_j=\bar I\,\bar\Delta+\mathrm{Cov}_w(I,\Delta)$.
  \item[(b)] The downstream slope measured on the pooled plain system,
  $\hat I=P(C_n=1\mid C_v=1)-P(C_n=1\mid C_v=0)$, is
  \[
    \hat I=\bar I+\frac{\mathrm{Cov}_w(z,I)}{\bar z}+\frac{\mathrm{Cov}_w(z,c)}{\bar z(1-\bar z)}.
  \]
  \item[(c)] \emph{Shared difficulty makes pooled predictions optimistic.} If types
  that are easier at $v$ are also easier downstream ($z$, $c$ and $I$ similarly
  ordered across types), the loop gains more on harder types ($I$ and $\Delta$
  oppositely ordered), and $\bar\Delta\ge0$, then
  $\sum_jw_jI_j\Delta_j\le\bar I\,\bar\Delta\le\hat I\,\bar\Delta$.
\end{enumerate}
\end{theorem}

The prediction $\hat I\bar\Delta$ is what one gets by measuring the pipeline's
rates on the pooled population and composing them. Part (b) separates two
errors: measuring the downstream slope by observation rather than by injecting
correct and wrong inputs adds the two covariance terms, and pooling over types adds
$-\mathrm{Cov}_w(I,\Delta)$ in (a). Part (c) signs our scalar gain-prediction
bias under its ordering assumptions; it does not sign the nonnegative
matrix-discrepancy metric of \citet{reitich2026correction}. The estimation target
here is rates per type, with slopes measured by injection
(Section~\ref{sec:estimation}).

\subsection{Robustness to model departures}
\label{sec:robustness}
Real nodes also depend on things A1 leaves out, such as task
difficulty or the content of their inputs rather than only its correctness.
The next proposition quantifies how uniform departures from the model weaken the
final-accuracy guarantee. It bounds how far the expected reward can move when
each conditional correctness probability is uniformly close to the model kernel.
Unlike the dominance conclusion, this approximation bound applies to any reward
in $[0,1]$, including rewards that are not monotone.

\begin{proposition}[Robustness]
\label{prop:robust}
Suppose that in the real plain system the probability that node $v$ is correct,
given everything that happened before it, is always within $\varepsilon_v$ of
$h_v(c)$, where $c$ is its parents' correctness, and that in the real looped system
it is within $\tilde\varepsilon_v$ of $\tilde h_v(c)$. Then for every metric $f$ with
values in $[0,1]$, real and model expectations differ by at most
$\sum_v\varepsilon_v$ (respectively $\sum_v\tilde\varepsilon_v$). Under the conditions
of Theorem~\ref{thm:dag}, the real looped system's accuracy is therefore at least
the real plain system's minus $\sum_v(\varepsilon_v+\tilde\varepsilon_v)$, which is
$2n\varepsilon$ when every error is $\varepsilon$.
\end{proposition}

\section{Placement, budgets and certification}
\label{sec:design}
The third question is how to use the preceding results to place and budget loops
and certify non-harm. We first compare local gains after accounting for their
downstream effect, then examine round budgets, verifier requirements, and
uncertainty in estimated rates. The allocation results concern fixed-round loops
within a task type; the acceptance-stopping composition guarantees have a separate
scope and do not establish the same allocation formulas.
\subsection{Importance and loop placement}
\label{sec:placement}

Once Theorems~\ref{thm:chain} and~\ref{thm:dag} establish conditions for non-harm, the next
question is where to spend a limited budget. Here we consider fixed-round loop
budgets within a task type, retaining the correctness-sufficiency assumptions of
the composition results. Acceptance-stopping composition safety alone does not
establish the allocation formulas below. Common heuristics such as placing a loop
only at the end or placing loops everywhere ignore that a node's value depends on
what lies downstream.
Theorem~\ref{thm:mixture}(d) and Corollary~\ref{cor:noisyrouting} already give
type-based round budgets. Here we consider the complementary question of where
to place rounds within a chain.

To compare placements, we need both the gain at a node and the fraction of that
gain passed downstream. Their product determines the change in final accuracy;
downstream importance alone is not enough. Holding round counts fixed isolates
the effect of a change at one node.

\begin{proposition}[Importance in a chain]
\label{prop:interact}
Under Assumptions~\ref{ass:a1} and~\ref{ass:a2}, fix all round counts.
A change $\delta$ in node $v$'s post-loop accuracy changes
final accuracy by $I_v\delta$, with
\[
  I_v=\prod_{m>v}s_m\cdot\prod_{m>v,\,m\in S}\lambda_m^{k_m}.
\]
Under the additional Assumption~\ref{ass:a3}, downstream loops weakly decrease absolute importance $|I_v|$ because each
factor $\lambda^k$ lies in $[0,1]$. When $I_v\ge0$, signed importance also weakly
decreases. If the intervening node slopes are nonnegative and intervening loops
satisfy Assumption~\ref{ass:a3}, an upstream loop that increases its post-loop accuracy at the current
configuration weakly raises a downstream loop's starting accuracy and therefore
weakly reduces its local gain $(\xs_v-x_v)(1-\lambda_v^{k_v})$.
\end{proposition}

For a single added loop, its local gain is therefore weighted by the slopes of
the remaining chain, giving the following placement criterion directly from
Theorem~\ref{thm:chain}(b).

\begin{corollary}[Best single loop]
Under Assumptions~\ref{ass:a1} and~\ref{ass:a2}, among single-loop configurations,
the best node maximizes
$\bigl(\prod_{m>v}s_m\bigr)\bigl(L_v(x^\emptyset_v)-x^\emptyset_v\bigr)$
[Theorem~\ref{thm:chain}(b)].
\end{corollary}

\subsection{Diminishing returns and budget allocation}
\label{sec:allocation}
Preserving the baseline and choosing the best round budget are different
questions. Greedy allocation gains a guarantee when additional rounds have
diminishing returns: each added round helps no more as other round counts grow.
The hypotheses of Theorem~\ref{thm:chain}(c) alone do not make final accuracy
DR-submodular on the integer lattice of round vectors $(k_v)$, as the following
counterexample shows.

\begin{proposition}[Non-harm does not imply diminishing returns]
\label{prop:notsubmodular}
Even under the conditions of Theorem~\ref{thm:chain}(c), final accuracy need not
be DR-submodular in the round counts.
\end{proposition}

The mechanism is the same as in Example~\ref{ex:interference}: once an upstream
loop pushes a node's input above its loop's limit, that loop's rounds have negative
gains that shrink geometrically. Excluding this case restores diminishing returns:

\begin{theorem}[Diminishing returns]
\label{thm:submodular}
Under Assumptions~\ref{ass:a1}--\ref{ass:a3}, consider a chain satisfying
Assumption~\ref{ass:a4}, so $s_m\ge0$ for every node, and set $\lambda_v=1$ at
nodes without a loop. Further,
suppose every looped node's pre-loop accuracy is at most its limit $\xs_v$ for every
round vector. Then final accuracy $F(k)$ is nondecreasing and DR-submodular in the
round vector $k=(k_v)$: one more round at any node never gains more at a larger
round vector.
\end{theorem}

For allocation, normalize the objective to $G(k)=F(k)-F(0)$. This preserves
marginals and DR-submodularity, and $G(0)=0$. Under the stronger condition just
proved, each round can be assigned to the node with the largest current
final-accuracy gain. The following standard greedy bound is also verified in
Lean for the unit-cost case.

\begin{corollary}[Unit-cost cardinality allocation]
\label{cor:cardinality}
Under Assumptions~\ref{ass:a1}--\ref{ass:a4} and the additional pre-loop accuracy
condition of Theorem~\ref{thm:submodular}, let $B\ge1$ be an integer
budget. Starting at zero, add one round at a node with the largest exact marginal
gain at each of $B$ iterations, giving $\hat k$. With no coordinate caps,
$\sum_v\hat k_v=B$, and for every $k$ with $\sum_vk_v\le B$,
\begin{equation}
\begin{aligned}
  G(\hat k)&\ge\bigl[1-(1-1/B)^B\bigr]G(k)\\
  &\ge(1-e^{-1})G(k).
\end{aligned}
\label{eq:cardinality-guarantee}
\end{equation}
\end{corollary}

This guarantee concerns gain over the baseline, not a fraction of total accuracy.
It assumes exact marginal evaluation, unit round costs, and only a total-round
constraint. It does not verify the faster algorithms discussed next.

With exact value-oracle access on a
finite enclosing integer box, \citet{soma2015lattice} give a
$1-1/e-\epsilon$ approximation to the optimal gain under the corresponding
budget assumptions: decreasing-threshold greedy for cardinality, continuous
greedy with estimation and rounding for an integral polymatroid, and
decreasing-threshold greedy with partial enumeration for a single positive-weight
knapsack. The polymatroid uses a normalized integer-valued monotone submodular
rank function and an independence oracle. Its guarantee is in expectation over rounding on a
successful estimation event of probability at least $2/3$; the knapsack
statement requires rescaling its internal tolerance. These are not guarantees
for ordinary greedy under arbitrary constraints, or for noisy empirical value
oracles. The structural theorem and the unit-cost bound above are formalized in
Lean; these cited algorithmic guarantees and their applicability remain external.

The gain of one more round at node $i$ factors as
$(1-\lambda_i)\lambda_i^{k_i}\cdot I_i\cdot(\xs_i-y_i)$, with $y_i$ the node's
pre-loop accuracy. The first factor falls with $k_i$, the importance $I_i$ falls with
rounds downstream (Proposition~\ref{prop:interact}), and the gap $\xs_i-y_i$ falls
with rounds upstream; the hypothesis keeps the gap nonnegative. To check the
hypothesis once before any search, write $\beta_v:=h_v(0)$ for the affine intercept
and set $u_1=x_1$ and $u_{v}=\beta_v+s_v\max(u_{v-1},\xs_{v-1})$, using the maximum
only at looped nodes. Then $u_v$ bounds node $v$'s pre-loop accuracy over all round
vectors, so $u_v\le\xs_v$
suffices. For pipelines of up to five nodes, all $2^n$ placements can simply be
enumerated.

\paragraph{Relation to prior work.} Inspection allocation in production lines
\citep{raz1986survey} provides historical context, while the pipeline studied by
\citet{singh2026snowball} benefits from checks at intermediate boundaries rather
than only at the end. Neither comparison supplies a universal early-placement
rule. Here an early loop's gain is
scaled by downstream slopes and by every later loop, and a repair can also break
correct work.

\subsection{Verifier-quality requirements}
\label{sec:verifier}

After comparing loop placements, we ask what verifier quality makes a chosen
loop non-harmful and how its threshold can be set over rounds.
Section~\ref{sec:estimation} then accounts for uncertainty when the required rates
are estimated from finite data. The single-loop baseline non-harm
condition uses the homogeneous fixed-round model with valid rates, without A3.
The decreasing-increment cost calculations retain A3; the distinct
acceptance-stopping conditions are given in Proposition~\ref{prop:stopaccept}
and Corollary~\ref{cor:stoploops}.

Holding the refiner's fix and break rates fixed turns the fixed-point comparison
into a requirement on verifier quality. We use
$\logit(v):=\ln(v/(1-v))$ and $\sigma(t):=1/(1+e^{-t})$ for the log-odds and
logistic functions, respectively.

\begin{theorem}[Verifier requirement]
\label{thm:verifier}
Under Assumption~\ref{ass:a2}, let $p,q,a,b\in(0,1]$ and $x_0\in(0,1)$.
\begin{enumerate}
  \item[(a)] $x_0\le\xs$ iff $x_0\,qb\le(1-x_0)\,pa$ iff
  $\dfrac{b}{a}\le\dfrac{p}{q}\cdot\dfrac{1-x_0}{x_0}$.
  \item[(b)] For a symmetric verifier ($a=v$, $b=1-v$), the loop helps for all $k$
  iff $\logit(v)\ge\logit(x_0)+\ln(q/p)$, so the minimum verifier accuracy is
  $v^\star=\sigma\bigl(\logit(x_0)+\ln(q/p)\bigr)$ with $\sigma$ the logistic
  function.
  \item[(c)] $v^\star$ is strictly increasing in $x_0$ and in $q/p$.
\end{enumerate}
\end{theorem}

The theorem turns verifier selection into a comparison with the refiner's repair
and damage rates. Part (a) applies to general verifier rates; part (b) gives the
required quality for a symmetric verifier. Both use the loop-rate definitions
and assumptions of the model, so applying the comparison to estimated rates also
requires the uncertainty checks in Section~\ref{sec:estimation}.

The quantities $p(1-x_0):qx_0$ are the prior odds that a proposed change is a fix
rather than a break, and $a:b$ is the verifier's likelihood ratio, so (a) says the
posterior odds that an \emph{accepted} change is a fix must be at least one. With
$\mathrm{ECR}=pa$ and $\mathrm{EIR}=qb$ this is the diagnostic condition of
\citet{liu2026selfcorrection}, following algebraically from the earlier
correctness decomposition of \citet{yang2024confidence}.
The factored form
separates what the refiner must achieve from what the verifier must achieve, and
(c) predicts that a loop that helped a weak base system can stop helping after the
base system improves, because the required verifier
accuracy rises with $x_0$ (Table~\ref{tab:vstar}). The Lean statements are in odds
form; the log-odds form follows because $\log$ is strictly increasing.

\begin{table}[!htbp]
  \caption{Minimum symmetric-verifier accuracy $v^\star$ for non-harm.
  For $p=q>0$, the break-even point is $v^\star=x_0$.}
  \label{tab:vstar}
  \centering
  \small
  \setlength{\tabcolsep}{4pt}
  \begin{tabular}{lccc}
    \toprule
    \shortstack{Base\\accuracy $x_0$} & \shortstack{Strong\\$p=.30$\\$q=.05$} & \shortstack{Medium\\$p=.20$\\$q=.10$} & \shortstack{Weak\\$p=.10$\\$q=.10$} \\
    \midrule
    50\% & 14.3\% & 33.3\% & 50.0\% \\
    60\% & 20.0\% & 42.9\% & 60.0\% \\
    70\% & 28.0\% & 53.8\% & 70.0\% \\
    80\% & 40.0\% & 66.7\% & 80.0\% \\
    90\% & 60.0\% & 81.8\% & 90.0\% \\
    \bottomrule
  \end{tabular}
\end{table}

\paragraph{A threshold schedule.} Appendix~\ref{app:schedule} establishes when
choosing the best verifier threshold each round is optimal over a fixed horizon.
Under its monotonicity condition, maximizing next-round accuracy also maximizes
accuracy at every later horizon. With a consistent optimizer choice, thresholds
tighten as accuracy rises. The evaluated settings show gains below one percentage
point over the best fixed threshold.

\paragraph{Per-node requirements.}
In a pipeline a loop's effect on final accuracy is scaled by its node's importance
$I_i$ (Proposition~\ref{prop:interact}), which matters once rounds cost something.

\begin{proposition}[Per-node requirement]
\label{prop:nodereq}
Under Assumptions~\ref{ass:a1} and~\ref{ass:a2}, let node $i$ have importance
$I_i>0$, accuracy $x_i$ entering its loop, refiner
rates $p_i,q_i$, and a cost $c$ per round in units of final accuracy. Assume
$(1-x_i)p_i+x_iq_i>0$. With a
symmetric verifier of accuracy $v$ ($a=v$, $b=1-v$), the first round at node $i$
pays for itself if and only if
\[
  v\ \ge\ \frac{x_iq_i+c/I_i}{(1-x_i)p_i+x_iq_i}.
\]
\end{proposition}

If $(1-x_i)p_i+x_iq_i=0$, every verifier gives zero first-round accuracy gain,
so no positive-cost round pays for itself; the displayed ratio is not used.
With $c=0$ this is Theorem~\ref{thm:verifier}(b) and does not depend on $I_i$. With
a cost, nodes whose errors matter less downstream need better verifiers, and no
verifier suffices once the right-hand side exceeds one. For a fixed-round loop
with the decreasing gains of Proposition~\ref{prop:stopping}, a first round that
does not pay for itself cannot be rescued by later rounds under that objective.
This argument does not apply to acceptance-stopping loops, whose increments can
change sign as Proposition~\ref{prop:stopaccept} shows.
A tunable verifier can be built from $M$ votes per round by varying how many must
accept, as in \citet{wu2026verify}.

\subsection{Finite-data certification and estimation}
\label{sec:estimation}

\paragraph{Certifying from estimates.} The preceding results give conditions on
the true rates. To use them with labeled calibration data, we ask whether
non-harm holds even at conservative confidence bounds: lower bounds on repair
and upper bounds on damage. Rare breaks make this uncertainty important. Let
$\Delta(p,q,a,b,x_0)=(1-x_0)pa-x_0qb$, so the loop helps iff $\Delta\ge0$.
This certification uses the homogeneous fixed-round baseline non-harm condition
for valid rates, without requiring A3. It does not certify the assumptions of the
model itself; applying composition guarantees still requires their stated hypotheses.

\begin{theorem}[Robust certificate]
\label{thm:certificate}
Under Assumption~\ref{ass:a2}, let $p,q,a,b,x_0\in[0,1]$. Suppose there are
random intervals with $P(p\ge p_{lo})$, $P(a\ge a_{lo})$,
$P(q\le q_{hi})$, $P(b\le b_{hi})$ and $P(x_0\le x_{0,hi})$ each at least
$1-\delta'$, with all endpoints in $[0,1]$. With probability at least
$1-5\delta'$, passing the endpoint check
$\Delta(p_{lo},q_{hi},a_{lo},b_{hi},x_{0,hi})\ge0$ implies that the loop does not
lower accuracy at any $k$.
\end{theorem}

The proof uses that $\Delta$ is nondecreasing in $p,a$ and nonincreasing in
$q,b,x_0$ on the unit cube, plus a union bound over the five intervals; both steps
are proved in Lean. In practice, estimate the rates on a separate calibration
set, form simultaneous bounds for all rates being checked, and evaluate the
non-harm condition at their conservative endpoints. The same argument certifies the conditions of
Theorems~\ref{thm:chain} and~\ref{thm:dag}, with one interval per estimated rate.
The probability bound controls a false certificate over calibration samples;
it is not a posterior probability conditional on passing. If several nodes or
input configurations are screened, simultaneous coverage must include every
interval used in that selection.

\paragraph{Quantities.}
For candidate gating, let $N(E)$ count calibration rounds satisfying event $E$.
Using the correctness and decision indicators of Section~\ref{sec:model}, estimate
\[
\begin{aligned}
	\hat p&=\frac{N(C=0,\widehat C=1)}{N(C=0)},\\
	\hat q&=\frac{N(C=1,\widehat C=0)}{N(C=1)},\\
	\hat a&=\frac{N(C=0,\widehat C=1,\mathsf{V}=1)}{N(C=0,\widehat C=1)},\\
	\hat b&=\frac{N(C=1,\widehat C=0,\mathsf{V}=1)}{N(C=1,\widehat C=0)}.
\end{aligned}
\]
The denominators include unchanged outcomes and rejected candidates wherever
eligible; sampling only observed correctness changes selects on the outcome.
For verify-then-regenerate loops, estimate $a,b$ as rejection fractions among
wrong and correct starts, respectively. Estimate $p,q$ among regenerated answers
conditional on rejection and the corresponding starting correctness. An empty
denominator means the rate is unestimated, not zero. Use the uninformative
interval $[0,1]$ for that rate or withhold certification; do not discard eligible
unchanged outcomes or substitute a zero estimate.
Measure slopes $s_m$ by injecting known-correct and known-wrong
inputs at a node, not by conditioning on the plain run's correctness
(Theorem~\ref{thm:bias}(b)). Stratify all estimates by task type, use only a
calibration split, and measure each loop in isolation.

\paragraph{Label requirements.}
Estimating the four rates separately requires starting-state and candidate
correctness labels, including candidates rejected by the verifier. If only the
effective flows $pa$ and $qb$ are needed, they can instead be estimated from
wrong-to-correct and correct-to-wrong retained transitions, divided by all wrong
and correct starts, respectively. Known planted starting states and exactly
unchanged retained answers can reduce annotation, but a change in text is not a
correctness label and a retained answer alone does not label a rejected candidate.
Injected known-wrong candidates following correct starts provide probes of $b$.
Synthetic breaks may be easier to catch than natural ones, so this probe can
underestimate the deployment false-accept rate. Injecting errors at an intermediate
node measures downstream slopes without full gold traces. When gold labels are
unavailable, no validated fallback estimator is supplied here. A latent-class
approach would need explicit identifiability assumptions; conditional independence
of same-family verifiers is not established. Such estimates should not be
substituted for independently labeled calibration.

\paragraph{Statistics.}
For independent binary observations, $\pm 5\%$ at 95\% needs 738 events by
Hoeffding's inequality \citep{hoeffding1963probability}, versus 385 by the
worst-case normal approximation. Breaks are rare, so $b$ needs the most data.
Clopper--Pearson intervals \citep{clopper1934use} give conservative binomial
coverage; Wilson score intervals \citep{wilson1927probable} are an approximate
alternative. Apply the non-harm test to lower bounds on $a,p$ and upper bounds on
$b,q$. For bootstrap uncertainty \citep{efron1979bootstrap}, resample independent
tasks with all their rounds kept together, not individual dependent rounds.
The reported task-resampling intervals are descriptive, not a coverage theorem
for dependent tasks or rare-event ratios such as $\xs$, $\lambda$, $K$ and $I_i$.

\section{Experiments}
\label{sec:experiments}

\pgfplotsset{
  expbar/.style={xbar, width=\columnwidth, height=3.5cm, bar width=7pt,
    xmin=0, enlarge x limits={upper, value=0.22}, ymin=-0.6,
    y dir=reverse, ytick distance=1,
    tick label style={font=\scriptsize}, label style={font=\scriptsize},
    axis x line*=bottom, axis y line*=left, xmajorgrids=true,
    major grid style={gray!25}, nodes near coords,
    every node near coord/.append style={font=\scriptsize,
      /pgf/number format/.cd, fixed, precision=0}}}

\paragraph{Experimental overview.}
We use six exploratory studies to measure repair and damage, compare placement
and cost, and test specified fault mechanisms. The same-start studies give each
policy the same saved answers, separating changes caused by checking from
differences in the starting work. Generated multi-step tasks with exact keys
compare single-pass, end-validation, and every-step policies; the 17-step study
examines single-pass and end validation with consensus as a reference. A
three-step placement pilot freezes predictions before testing all eight
placements on fresh tasks. Reserved GSM8K questions compare one pass, sampling,
refinement, and validation on a public benchmark without policy tuning on those
questions. Finally, synthetic tool-call workflows with injected faults test
specified generation, checking, and revision mechanisms. Matched loop and
unrolled-DAG implementations provide a semantic consistency check, not
independent evidence about topology.
None of these tests the mixture or verifier-threshold results directly; those
rest on the theory and the numerical checks. All results are exploratory, and costs
are measured, not matched.

\paragraph{Setup.}
A work node is one generation step. Terminal correctness scores the final answer;
all-node correctness requires every retained work output to be correct. Single-pass
execution generates each node once without validation. End validation checks the finished trajectory, and every-step
validation checks after each node. Independently generated policy runs share tasks
but not starting answers; saved same-start comparisons are labeled as such. The
controlled tool-call study instead reuses identical cached model requests across
policies and perturbation conditions. Gold keys are not included in model prompts
or used by the policies to choose retries, stopping, routing or votes. They are
used for offline grading and synthetic fault construction; the perturbation
wrapper also uses correctness to flip checker decisions. A checker accepting an answer is not a
correctness label. Model settings are in Appendix~\ref{app:compute}. GSM8K is Grade
School Math 8K. The controlled tool-call study uses synthetic tasks inspired by the
Berkeley Function Calling Leaderboard (BFCL); it does not report an official BFCL score.

\paragraph{Does checking repair or damage the same starting answer?}
Different runs start from different generations, so a gap between policies can
just be luck in the first draw. Here we save one answer sequence per task and give
that same work to keep-as-is, validation/repair, and a three-sample consensus
reference. Natural errors and deliberately edited errors are kept separate.

In same-start V1, all eight held-out natural tasks started correct, so there
was nothing to repair: keep and validation finished 8/8 and consensus 7/8.
Table~\ref{tab:costs} gives the recorded study cost.
Same-start V2 adds three cohorts in which we corrupt seven
saved intermediate outputs each. Descendants are not regenerated, so an edited
intermediate can sit beside a correct final answer. One shared execution failure
affects every policy, so natural tasks score 7/8 throughout and still give no
natural repair rate.

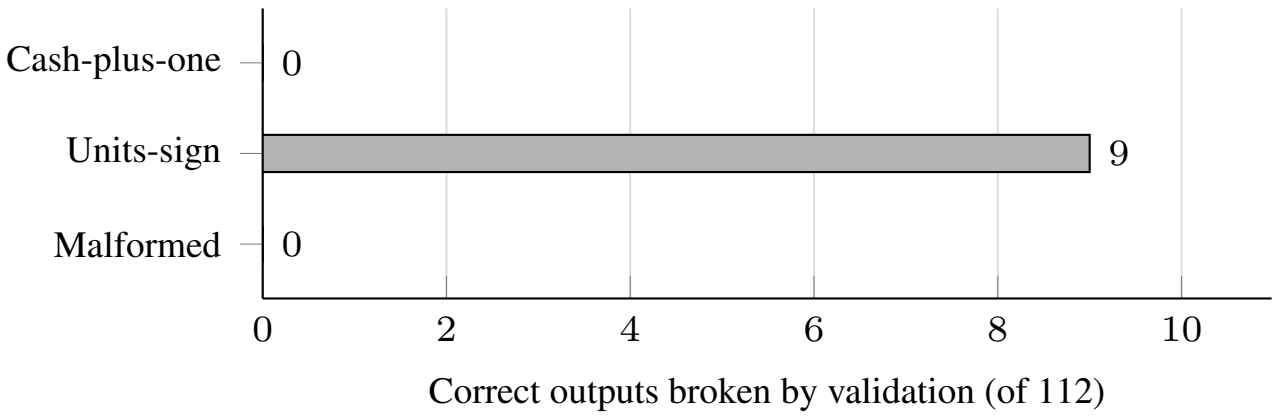
\begin{figure}[!htbp]
  \centering
  \begin{tikzpicture}
    \begin{axis}[expbar, yticklabels={Cash-plus-one, Units-sign, Malformed},
      ytick={0,1,2}, ymax=2.6, xlabel={Correct outputs broken by validation (of 112)}]
      \addplot[fill=gray!60] coordinates {(0,0) (9,1) (0,2)};
    \end{axis}
  \end{tikzpicture}
  \caption{Correct intermediate outputs damaged by validation in the same-start V2
  interventions. Each cohort has 112 initially correct outputs.}
  \label{fig:exp-damage}
\end{figure}

Table~\ref{tab:samestart} and Figure~\ref{fig:exp-damage} report repair and damage
separately from final accuracy. Validation repaired every edited output, but in the
units-sign cohort it also broke 9 of 112 correct ones and lost a final answer,
which is why we count damage as well as repair. These are interventions, not
natural errors, and they do not show a terminal gain.

\begin{table}[!htbp]
  \caption{Same-start V2 interventions. Final correctness is task-level; repair and
  damage count edited and initially correct intermediate outputs, respectively.}
  \label{tab:samestart}
  \centering
  \small
  \setlength{\tabcolsep}{3pt}
  \begin{tabular}{lrrrr}
    \toprule
    Cohort & \shortstack{Keep\\final} & \shortstack{Validation\\final} & Repair & Damage \\
    \midrule
    Cash-plus-one & 7/8 & 7/8 & 7/7 & 0/112 \\
    Units-sign & 7/8 & 6/8 & 7/7 & 9/112 \\
    Malformed & 7/8 & 7/8 & 7/7 & 0/112 \\
    \bottomrule
  \end{tabular}
\end{table}

Same-start V2 used 1,429 calls and 903,679 recorded tokens, though usage is incomplete, and
interventions are never pooled with natural errors.

\paragraph{Where to check in generated multi-step tasks.}
Next we ask what end checking and every-step checking buy over single-pass execution, and
what they cost. Each policy generates its own trajectory on the same task, so this
is a paired-task comparison, not a repair of identical starting answers. End
validation recomputes the trajectory from the original inputs and can rerun a
suffix; every-step validation checks each node against its parents' outputs and the
top-level inputs and can rerun that node. The two are not cost-equivalent.

The suite has 29 tasks: 15 ledger chains, eight two-stage document tasks, and six
keyed chains. All 87 scheduled executions completed, and every policy got every
final answer and every retained node right (Table~\ref{tab:gen-new}).

\begin{table}[!htbp]
  \caption{Three policies on 29 generated tasks. Costs are realized totals;
  workflow seconds sum workflow durations.}
  \label{tab:gen-new}
  \centering
  \small
  \setlength{\tabcolsep}{3pt}
  \begin{tabular}{lrrr}
    \toprule
    Measurement & \shortstack{Single\\pass} & \shortstack{End\\validation} & \shortstack{Every-step\\validation} \\
    \midrule
    Final correct & 29/29 & 29/29 & 29/29 \\
    All-node correct & 29/29 & 29/29 & 29/29 \\
    Calls & 162 & 205 & 326 \\
    Tokens & 50,014 & 83,511 & 182,202 \\
    Workflow seconds & 356.055 & 493.246 & 884.654 \\
    \bottomrule
  \end{tabular}
\end{table}

\begin{figure}[!htbp]
  \centering
  \begin{tikzpicture}
    \begin{axis}[expbar, width=0.85\columnwidth,
      yticklabels={Single pass, End validation, Every-step validation},
      ytick={0,1,2}, ymax=2.6, xlabel={Recorded tokens (thousands)},
      every node near coord/.append style={/pgf/number format/.cd, fixed, precision=1}]
      \addplot[fill=gray!60] coordinates {(50.014,0) (83.511,1) (182.202,2)};
    \end{axis}
  \end{tikzpicture}
  \caption{Recorded tokens on 29 generated tasks; all three policies scored 29/29.}
  \label{fig:exp-gen-tokens}
\end{figure}
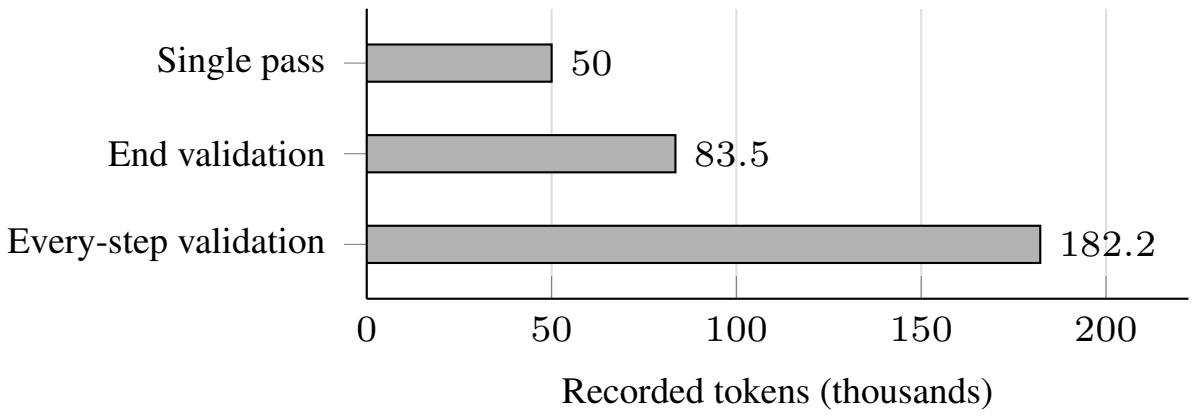

Both validation policies repaired one trajectory on the same ledger chain: end
validation caught an error at node 3 and reran the 13-node suffix, and every-step
validation caught one at node 8 and reran that node. Single-pass execution was already
correct on that chain, so this is repair within each validation run, not a win over
the single-pass baseline. End validation made 30 checks (29 ACCEPT,
one REVISE) and every-step validation 163 (162 ACCEPT, one REVISE), with nothing
left unresolved. Scores are at the ceiling, so what differs is cost
(Figure~\ref{fig:exp-gen-tokens}).

\begin{figure}[!htbp]
  \centering
  \begin{tikzpicture}
    \begin{axis}[expbar, yticklabels={{\shortstack{Rep.\ 1\\single pass}},
      {\shortstack{Rep.\ 1\\End}}, {\shortstack{Rep.\ 2\\single pass}},
      {\shortstack{Rep.\ 2\\End}}},
      ytick={0,1,2,3}, ymax=3.6, height=4cm, xmax=29,
      xlabel={Correct tasks (of 29 scheduled)}]
      \addplot[fill=gray!60] coordinates {(29,0) (29,1) (27,2) (29,3)};
    \end{axis}
  \end{tikzpicture}
  \caption{Correct answers out of 29 scheduled tasks per repetition. Repetition 2
  single-pass execution had one incomplete and one wrong result.}
  \label{fig:exp-gen-earlier}
\end{figure}
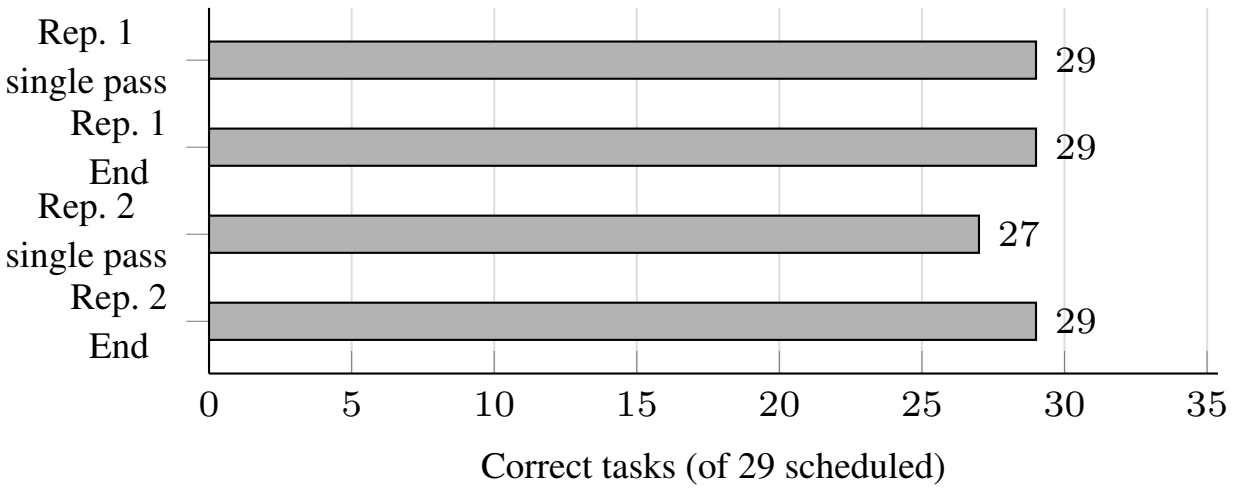

Two earlier single-pass/end-validation repetitions on the same suite are kept as separate
runs, not pooled with the new one, and every scheduled task stays in the
denominator (Table~\ref{tab:gen-earlier}, Figure~\ref{fig:exp-gen-earlier}).

\begin{table}[!htbp]
  \caption{Two repetitions on the same 29 generated tasks, retaining every
  scheduled task in each denominator. ``End'' denotes end validation.}
  \label{tab:gen-earlier}
  \centering
  \small
  \setlength{\tabcolsep}{3pt}
  \begin{tabular}{lrrrr}
    \toprule
    & \multicolumn{2}{c}{Repetition 1} & \multicolumn{2}{c}{Repetition 2} \\
    \cmidrule(lr){2-3}\cmidrule(lr){4-5}
    Measurement & Single pass & End & Single pass & End \\
    \midrule
    Completed & 29/29 & 29/29 & 28/29 & 29/29 \\
    Correct & 29/29 & 29/29 & 27/29 & 29/29 \\
    Calls & 162 & 202 & 148 & 191 \\
    Tokens & 49,866 & 81,986 & 46,408 & 79,052 \\
    \bottomrule
  \end{tabular}
\end{table}

\paragraph{17-step tasks.}
The 17-step tasks test whether errors propagate and whether checking is worth
its cost. Single-pass execution and end validation are the main comparison, with three-sample
consensus as a reference. The policies start from independent generations, so a
score difference does not show that the checker repaired the single-pass answer.

\begin{figure}[!htbp]
  \centering
  \begin{tikzpicture}
    \begin{axis}[expbar, width=0.94\columnwidth,
      yticklabels={Single pass, End validation, Consensus},
      ytick={0,1,2}, ymax=2.6, xlabel={Calls (24 runs per policy)}]
      \addplot[fill=gray!60] coordinates {(408,0) (443,1) (1224,2)};
    \end{axis}
  \end{tikzpicture}
  \caption{Calls over 24 runs on 17-step tasks. Final correctness: single pass
  23/24; end validation and consensus 24/24.}
  \label{fig:exp-hard-calls}
\end{figure}
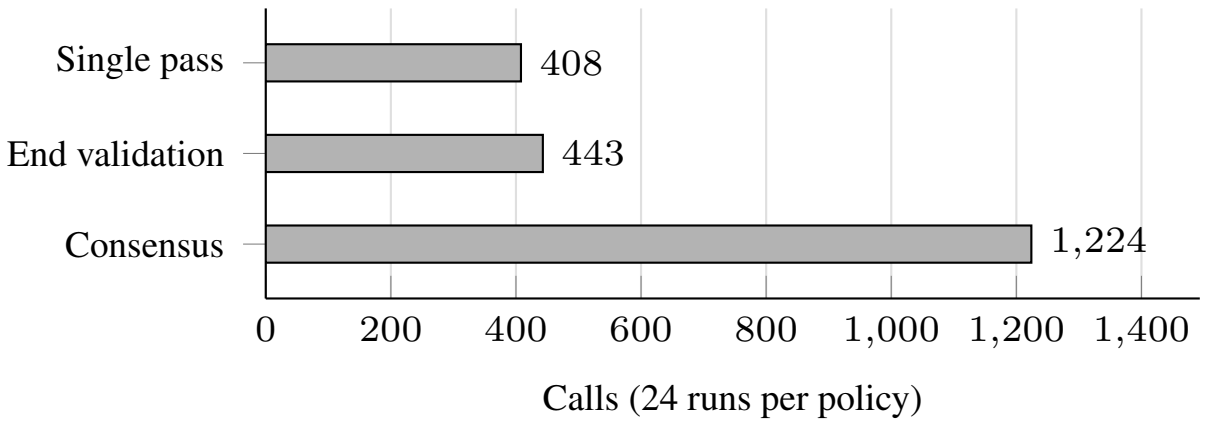

Twelve generated tasks have 17 work nodes arranged as chains and serial diamonds,
two repeats each. Each policy reserves up to 52 calls, though realized calls and
tokens differ. All 72 retained trials completed. These scores describe the
retained evaluation trials rather than success over all initial attempts.
Archived infrastructure attempts are excluded from this evaluation set; their
unknown request usage is also excluded from measured cost totals.
Table~\ref{tab:hard} reports accuracy and cost; Figure~\ref{fig:exp-hard-calls}
compares call counts.

\begin{table}[!htbp]
  \caption{17-step tasks: 12 tasks, two repeats per policy. Costs exclude
  judging and archived failures.}
  \label{tab:hard}
  \centering
  \small
  \setlength{\tabcolsep}{3pt}
  \begin{tabular}{lrrr}
    \toprule
    Measurement & \shortstack{Single\\pass} & \shortstack{End\\validation} & \shortstack{Three-trajectory\\consensus} \\
    \midrule
    Terminal correct & 23/24 & 24/24 & 24/24 \\
    All-node correct & 23/24 & 24/24 & 24/24 \\
    Calls & 408 & 443 & 1,224 \\
    Tokens & 201,849 & 335,891 & 605,421 \\
    \bottomrule
  \end{tabular}
\end{table}

End validation had one per-repeat win over single-pass execution, no losses, and 23 ties.
Averaged within tasks, the task-cluster bootstrap 95\% interval for the accuracy
difference is $[0, 12.5]$ percentage points and the exploratory two-sided task
sign-flip $p$-value is 1.0; only one task contributes. All 24 initial trajectories
in the end-validation arm were already correct, so there was no repair
opportunity, and one correct trajectory was falsely rejected. With a small
synthetic sample this is neither evidence of a general winner nor of natural-error
repair, and it cannot rule out harm on unseen task types.

\paragraph{Predicting the effect of where checks are placed.}
Before running anything, we want to know whether measurements on a few development
tasks can predict how each check placement will do. A three-step chain has eight
placements: 000 is no checks, 001 is the last step only, and 111 is every step.
Four development tasks calibrate the chain. We predict every placement from
isolated measurements, freeze the predictions, then run all eight placements on
eight fresh tasks. This tests prediction and placement, not whether an ACCEPT
verdict alone establishes correctness.

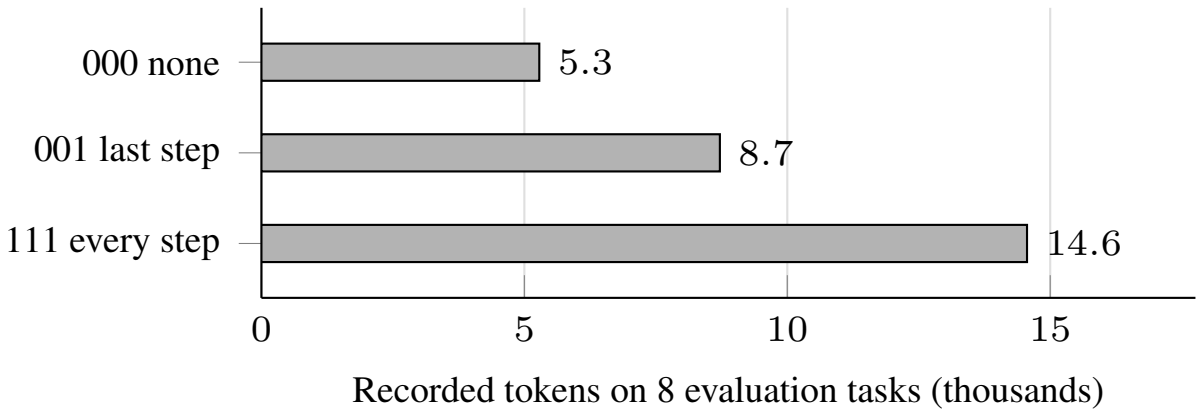
\begin{figure}[!htbp]
  \centering
  \begin{tikzpicture}
    \begin{axis}[expbar, width=0.94\columnwidth,
      yticklabels={000 none, 001 last step, 111 every step},
      ytick={0,1,2}, ymax=2.6, xlabel={Recorded tokens on 8 evaluation tasks (thousands)},
      every node near coord/.append style={/pgf/number format/.cd, fixed, precision=1}]
      \addplot[fill=gray!60] coordinates {(5.284,0) (8.718,1) (14.559,2)};
    \end{axis}
  \end{tikzpicture}
  \caption{Per-placement token costs, recorded for three of eight placements.
  Every placement scored 8/8.}
  \label{fig:exp-placement}
\end{figure}

All 64 task-placement executions had correct final and intermediate outputs, and every placement had been
predicted to reach 100\%. This ceiling result does not show the predictions
are precise away from the ceiling, that any placement improves accuracy, or that
per-type prediction beats pooled prediction. Table~\ref{tab:placement-pilot} and
Figure~\ref{fig:exp-placement} give the recorded costs.

\begin{table*}[!tp]
  \caption{Three-step placement pilot with predictions frozen before evaluation.
  Costs are realized, not matched.}
  \label{tab:placement-pilot}
  \centering
  \small
  \begin{tabular}{>{\raggedright\arraybackslash}p{4.5cm}>{\raggedright\arraybackslash}p{5.0cm}>{\raggedright\arraybackslash}p{6.1cm}}
    \toprule
    Measurement & Observed result & Interpretation \\
    \midrule
    Development / evaluation tasks & 4 / 8 & Predictions frozen before fresh-task execution \\
    All eight placements & 64/64 terminal and all-node correct & Predicted 100\% for every placement; ceiling \\
    No checks (000) & 24 calls; 5,284 tokens & Eight evaluation tasks \\
    Last step only (001) & 32 calls; 8,718 tokens & Eight evaluation tasks \\
    Every step (111) & 48 calls; 14,559 tokens & Eight evaluation tasks \\
    Calibration & 624 calls; 204,287 tokens & Development measurements \\
    All-placement evaluation & 288 calls; 79,389 tokens & Fresh-task execution \\
    Combined recorded cost & 912 calls; 283,676 tokens & Calibration plus evaluation, not equal spending \\
    \bottomrule
  \end{tabular}
\end{table*}

\paragraph{GSM8K evaluation.}
We want to see how the answer policies compare on a public benchmark they were not
tuned on. We sampled 100 of the 1,319 official GSM8K test questions
\citep{cobbe2021gsm8k}. None was used to pick
prompts or settings, and none matches the 7,473-question training split after
whitespace normalization. The task mapping and paired analysis were frozen before
execution. Public pretraining exposure is unknown, and the sample is descriptive,
not a power calculation.

One pass generates once; sampling takes the plurality numeric answer of three
generations; refinement revises its first answer once; validation checks it and may
allow one repair and recheck. Each method makes its own first answer, so tasks are
paired but starting answers are not shared. Official keys are used only for
grading. All methods use \texttt{gpt-5.5-2026-04-24} at temperature 0.7 with a
4,096-output-token limit per call.

\begin{table}[!htbp]
  \caption{Reserved GSM8K results using official keys. Costs are realized totals;
  request seconds sum individual request durations, not batch makespan.}
  \label{tab:gsm8k}
  \centering
  \small
  \setlength{\tabcolsep}{3pt}
  \begin{tabular}{lrrrr}
    \toprule
    Measurement & \shortstack{One\\pass} & \shortstack{Three\\samples} & \shortstack{One\\refinement} & Validation \\
    \midrule
    Correct & 97/100 & 97/100 & 97/100 & 97/100 \\
    Calls & 100 & 300 & 200 & 200 \\
    Tokens & 23,688 & 68,941 & 52,344 & 46,870 \\
    Request seconds & 271.1 & 773.2 & 534.9 & 475.9 \\
    \bottomrule
  \end{tabular}
\end{table}

\begin{figure}[!htbp]
  \centering
  \begin{tikzpicture}
    \begin{axis}[expbar, width=0.94\columnwidth,
      yticklabels={One pass, Three samples, One refinement, Validation},
      ytick={0,1,2,3}, ymax=3.6, height=4cm,
      xlabel={Recorded tokens on 100 questions (thousands)},
      every node near coord/.append style={/pgf/number format/.cd, fixed, precision=1}]
      \addplot[fill=gray!60] coordinates {(23.688,0) (68.941,1) (52.344,2) (46.870,3)};
    \end{axis}
  \end{tikzpicture}
  \caption{Recorded tokens for four GSM8K policies; all scored 97/100 and missed
  the same three questions.}
  \label{fig:exp-gsm8k}
\end{figure}
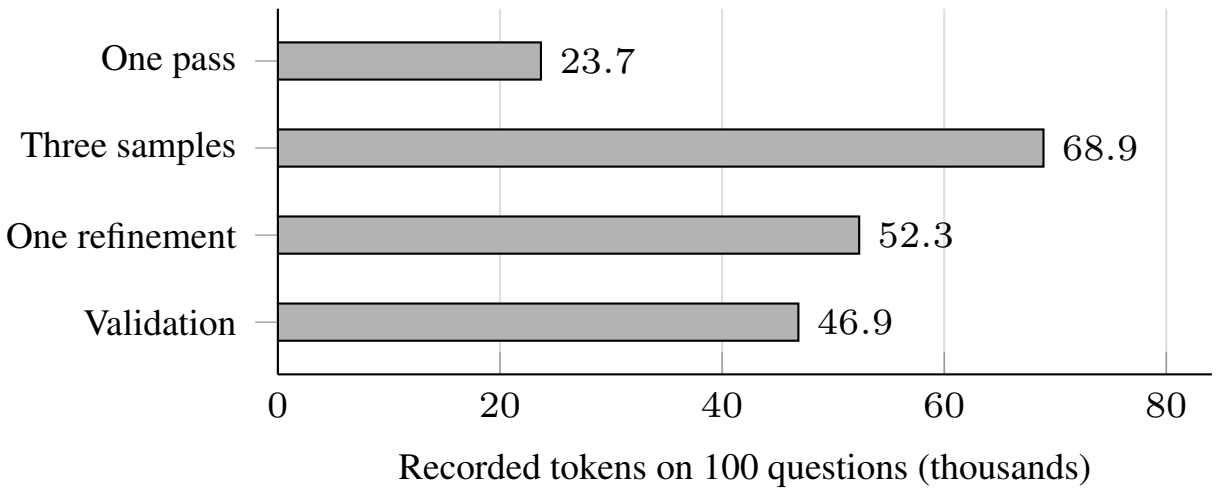

All four policies scored 97/100 and missed the same three questions, so every
paired difference is zero (Table~\ref{tab:gsm8k}). The bootstrap interval is $[0, 0]$ only because the
correctness vectors are identical, which does not show equivalence. Validation
accepted all 100 answers and triggered no repair. Extra sampling, refinement and
checking bought no accuracy here and cost more (Figure~\ref{fig:exp-gsm8k}).

We found after the fact that three reference answers look ambiguous or
inconsistent, for example a travel total that could mean tickets alone or tickets
plus supplies. This was not a prespecified scoring rule, so we left every key
unchanged and report official accuracy; any adjudicated reanalysis would be
reported separately.

The placement pilot leaves predictions away from the accuracy ceiling untested.
Testing them requires multi-node benchmark graphs with independently validated
intermediate answers and comparisons of per-type and pooled predictions. The
controlled tool-call study below instead tests feedback and checking under
injected faults.

\paragraph{Controlled tool-call study.}
On natural runs every policy sits at the ceiling, so we injected faults to see
where checking matters. We generated tool-call workflows with hidden gold calls and
graded each response deterministically on function name, exact argument set, types,
values and bindings to earlier steps. BFCL's official metrics
\citep{patil2025bfcl} allow normalized or alternative argument values and, in
multi-turn tasks, check backend state; ours is stricter and is not a BFCL score.

\begin{table*}[!t]
  \caption{Controlled tool-call stress test on 60 held-out tasks. Cells report
  task success / node accuracy. Fault percentages apply to fresh generations;
  revisions have separate faults, and identical requests share cached responses.}
  \label{tab:bfcl}
  \centering
  \footnotesize
  \setlength{\tabcolsep}{4pt}
  \begin{tabular}{>{\raggedright\arraybackslash}p{4.4cm}*{4}{>{\centering\arraybackslash}p{1.9cm}}>{\centering\arraybackslash}p{2.6cm}}
    \toprule
    Policy & Natural & 30\% fresh faults & 30\% fresh faults + weak checker & 50\% fresh faults + weak checker + failed repair & Mean logical calls (natural) \\
    \midrule
    DAG one-pass & 1.000 / 1.000 & 0.233 / 0.744 & 0.233 / 0.744 & 0.017 / 0.537 & 5.33 \\
    DAG blind redraw & 1.000 / 1.000 & 0.633 / 0.912 & 0.350 / 0.812 & 0.050 / 0.644 & 10.67 \\
    DAG local feedback & 1.000 / 1.000 & 1.000 / 1.000 & 0.500 / 0.894 & 0.150 / 0.725 & 10.67 \\
    DAG pooled feedback & 1.000 / 1.000 & 0.950 / 0.991 & 0.467 / 0.875 & 0.133 / 0.706 & 10.67 \\
    Loop pooled feedback & 1.000 / 1.000 & 0.950 / 0.991 & 0.467 / 0.875 & 0.133 / 0.706 & 10.67 \\
    DAG end-to-end backtracking & 1.000 / 1.000 & 1.000 / 1.000 & 0.450 / 0.834 & 0.183 / 0.647 & 6.33 \\
    Loop end-to-end backtracking & 1.000 / 1.000 & 1.000 / 1.000 & 0.450 / 0.834 & 0.183 / 0.647 & 6.33 \\
    \bottomrule
  \end{tabular}
\end{table*}

\begin{figure*}[!t]
  \centering
  \begin{tikzpicture}
    \begin{axis}[width=0.85\textwidth, height=5.2cm, ymin=0, ymax=1.05,
      xmin=-0.2, xmax=3.2, xtick={0,1,2,3},
      xticklabels={Natural, 30\% fresh faults, {\shortstack{30\% fresh faults\\+ weak checker}},
        {\shortstack{50\% fresh faults\\+ weak checker\\+ failed repair}}},
      xticklabel style={font=\scriptsize}, yticklabel style={font=\scriptsize},
      ylabel={Task success}, label style={font=\scriptsize}, ymajorgrids=true,
      major grid style={gray!25},
      legend style={font=\scriptsize, at={(0.5,-0.2)}, anchor=north,
        legend columns=5, draw=none}]
      \addplot[black, dotted, mark=o] coordinates {(0,1.0) (1,0.233) (2,0.233) (3,0.017)};
      \addlegendentry{One-pass}
      \addplot[gray, dashed, mark=square*] coordinates {(0,1.0) (1,0.633) (2,0.350) (3,0.050)};
      \addlegendentry{Blind redraw}
      \addplot[blue!70!black, solid, mark=*] coordinates {(0,1.0) (1,1.0) (2,0.500) (3,0.150)};
      \addlegendentry{Local feedback}
      \addplot[red!70!black, dashdotted, mark=triangle*] coordinates {(0,1.0) (1,0.950) (2,0.467) (3,0.133)};
      \addlegendentry{Pooled feedback}
      \addplot[green!40!black, solid, mark=diamond*] coordinates {(0,1.0) (1,1.0) (2,0.450) (3,0.183)};
      \addlegendentry{Backtracking}
    \end{axis}
  \end{tikzpicture}
  \caption{Task success on 60 held-out tasks under synthetic fresh-generation
  faults. Matched loop curves are omitted because they share cached responses
  and coincide with DAG curves. Local feedback and backtracking overlap at 30\% fresh faults.}
  \label{fig:exp-bfcl}
\end{figure*}
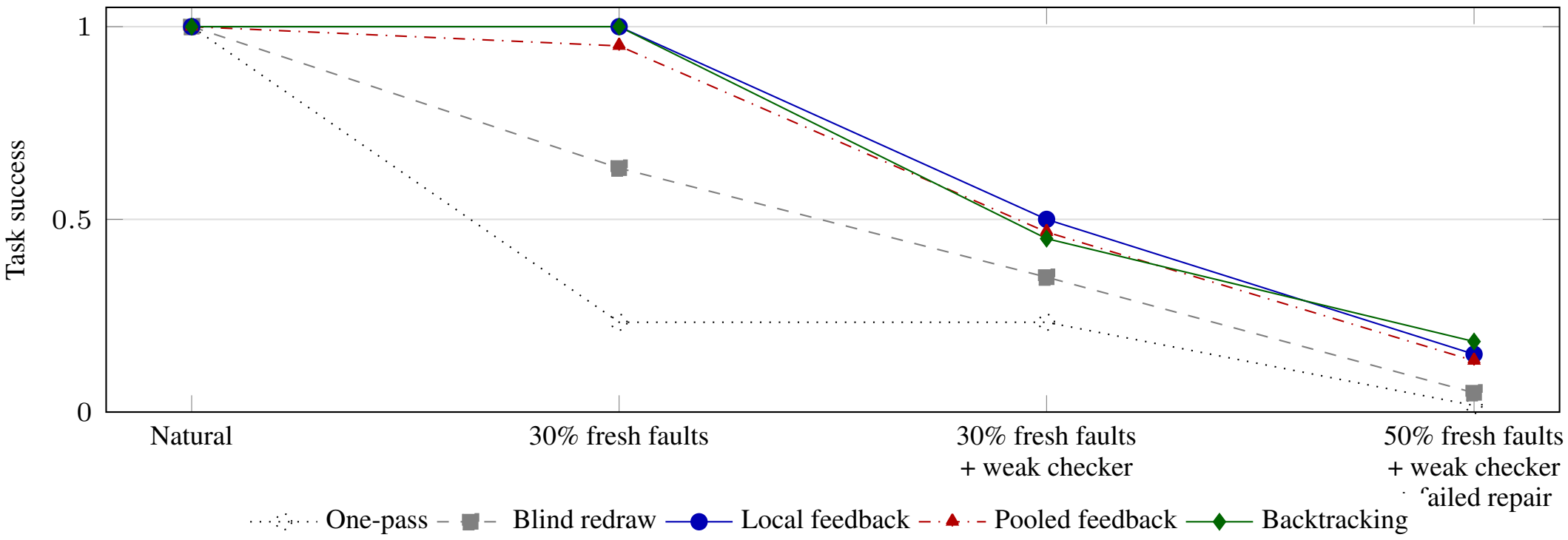

A bounded loop can be unrolled into a DAG by representing its allowed iterations
as forward steps.
We compare five behaviors, each as a forward DAG and, where the semantics match, as
a bounded loop: one-pass (generate each node once, the low-cost baseline); blind
redraw (check, then regenerate without feedback); local feedback (the checker's
problem goes to the reviser); pooled feedback (unused calls move to harder nodes);
and end-to-end backtracking (one workflow-level check, then revise the blamed
node). Matched loops and DAGs share the same logic, request identities and cached
responses. Their equality checks implementation consistency; it is not an
independent randomized comparison of cyclic and acyclic execution.

The wrapper perturbs real model responses after they are returned. Blind redraw
calls fresh generation again and receives its generation-fault overlay; a
feedback revision uses a separate repair-failure overlay. These rates need not be
equal. Checker misses and false alarms are imposed using offline correctness
labels. Thus the conditions compare feedback together with specified transition
mechanisms, not feedback alone. Appendix~\ref{app:compute} distinguishes cached
logical calls from unique physical requests and documents the remaining
reproducibility limits.

In a 576-cell simulation grid with 600 tasks per cell, equivalent loops and
unrolled DAGs gave identical results in every cell, and feedback-guided revision
beat blind redraw in 293 cells under the imposed repair and generation rates.
These are properties of that simulator, not measured natural repair rates.
In the live-response study on 60 held-out tasks, every policy
reached 1.000 on the natural run. Under injected faults they separate
(Table~\ref{tab:bfcl}, Figure~\ref{fig:exp-bfcl}): at 30\% fresh faults, local feedback
and backtracking reach 1.000, pooled feedback 0.950, blind redraw 0.633 and
one-pass 0.233, and a weak checker lowers the policies that use one.

Matched loops and DAGs had identical accuracy and logical call counts by their
shared semantics and response bank. The other score differences depend jointly
on feedback, fault overlays, checker quality, placement and budget allocation.
Task-level discordance counts and a prespecified paired-inference protocol are
needed to quantify uncertainty. The observed gaps alone do not establish a
general feedback advantage, and sample size alone supplies no fixed detectable
effect threshold.

\section{Limitations}
\label{sec:limitations}

The guarantees are conditional on the stated probabilistic assumptions. Binary
correctness abstracts away error severity and answer content; shared difficulty,
correlated checking and regeneration errors, and changing rates can violate the
assumptions of particular results. Formal verification establishes the mathematical
claims under their hypotheses, not the applicability of those hypotheses to every
agent workflow.

The empirical results characterize the evaluated tasks, models and policies.
Accuracy ceilings and identical observed outcomes leave differences unresolved
rather than establishing equivalence, and repair performance requires sufficient
incorrect starting answers to measure. Synthetic perturbations characterize
specified error mechanisms and need not represent natural mistakes. Public
benchmark exposure is unknown, and single-task policy results do not directly
validate multi-step composition predictions.

Policy comparisons also depend on how trajectories and compute are matched.
Task pairing does not imply shared starting answers, and equal call-budget caps
do not imply equal realized compute. Shared cached responses make matched arms
dependent, while separate generation and revision fault rates prevent attributing
their differences to feedback alone. Equality of matched loop and unrolled-DAG
implementations applies to their shared execution semantics, not to arbitrary
state or context choices. Further evaluation should test predictions away from
accuracy ceilings, match realized compute, and assess transfer across domains.

\paragraph{Broader impacts.}
Measuring when checks help can reduce unnecessary model calls and improve the
reliability and accessibility of multi-step systems. Added checking also consumes
compute, can corrupt correct work, and can create false confidence when an
incorrect answer is accepted; a deployment that treats acceptance as assurance may
amplify downstream harm. Repeated prompts and retained traces can expose sensitive
inputs. Appropriate mitigations include independent outcome audits, cost and
failure monitoring, data minimization and redaction, restricted trace retention,
and human oversight for consequential decisions. These experiments do not
demonstrate safety, fairness, or reliability in high-stakes deployment.

\section{Conclusion}
\label{sec:conclusion}

Local loop quality alone does not determine workflow quality: dependencies and
task heterogeneity determine whether repair gains survive to the final answer.
Under the stated assumptions, we prove when isolated local checks jointly
preserve baseline accuracy in chains and give conditional guarantees for general
DAGs. Counterexamples show why marginal and pooled checks can fail. The same
analysis connects local gains to loop placement and verifier requirements, with
certificates for uncertainty in estimated rates. Lean checks the mathematical
results within the scope described in Appendix~\ref{app:lean-coverage}.

The same-start interventions document both repair and damage on edited
intermediate outputs, while several generated-task
comparisons reach accuracy ceilings at higher realized costs for checking. On the reserved GSM8K sample, all
four policies had the same observed official-key accuracy; validation triggered
no repairs, and one-pass generation had the lowest realized cost. In the
controlled tool-call study, policy scores separate under synthetic faults applied
to shared model responses, characterizing their responses to separately specified
generation and revision faults. Matched loop and unrolled-DAG policies give
identical results under equivalent execution semantics. These designs assess
specified fault mechanisms and implementation consistency; isolating feedback's
benefit or a topology advantage requires separate comparisons. Smaller differences
between checking strategies remain uncertain at this sample size.

Our practical recommendation is to start from a low-cost single-pass baseline and add
validation only when measured repairs, damage, and realized cost justify it:
choose the accuracy measure and acceptable cost before evaluation, then test
whether checking improves that measure on held-out tasks while monitoring damage.
This treats loop placement and verifier quality as measurable design choices
rather than assuming that repetition itself improves a workflow.

\bibliography{references}
\bibliographystyle{references}

\newpage
\appendix
\onecolumn
\section*{Appendix}

\section{A per-round threshold schedule}
\label{app:schedule}

Most verifiers (reward models, LLM judges, test suites with a tolerance) output a
score that a threshold turns into accept or reject, usually fixed once by hand. Let
the operating points $b\in[0,1]$ form a ROC curve $a=R(b)$ with $R$ continuous and
nondecreasing, so one round maps $F(x,b)=x+(1-x)pR(b)-xqb$. A schedule is a sequence
$(b_0,b_1,\dots)$; the greedy schedule picks $b_k\in\arg\max_bF(x_k,b)$.

We consider a fixed horizon in which every answer undergoes every round, rather
than stopping at acceptance. The next theorem asks whether maximizing the next
round's accuracy can sacrifice accuracy at a later horizon; its monotonicity
condition rules out that possibility.

\begin{theorem}[Per-round schedule]
\label{prop:roc}
Under Assumption~\ref{ass:a2} at each fixed operating point, let $p,q\in[0,1]$
and let $R:[0,1]\to[0,1]$ be continuous and nondecreasing.
\begin{enumerate}
  \item[(a)] \emph{Greedy is optimal.} If $pR(b)+qb\le1$ for all $b\in[0,1]$, then for every
  horizon and every schedule, the greedy schedule reaches at least the same accuracy.
  \item[(b)] \emph{Threshold tightening.} $F$ has decreasing differences in $(x,b)$, so the
  greedy operating point can be chosen nonincreasing in $x$; along any increasing
  accuracy path the greedy thresholds tighten. If $R$ is differentiable and strictly
  concave with an interior optimum and $(1-x)p>0$, it satisfies
  $R'(b^\star)=xq/[(1-x)p]$.
\end{enumerate}
\end{theorem}

Early on most changes are fixes, so the gate should accept liberally; later most
answers are already correct, so changes are more often breaks and the gate should
tighten. Part (a) guarantees that tuning round by round is not myopic: being ahead
now cannot make the loop fall behind later. We currently assess the gain over the
best single threshold numerically (Table~\ref{tab:schedulegap}); a bound in terms
of the curvature of $R$ remains open. After five rounds the gain is below one
point and is largest at low starting accuracy because both accuracy and the best
threshold change most across rounds. Operating-point analyses include parallel
selection and sequential rejection sampling
\citep{khalaf2025inference,dorner2025roc}, while \citet{yu2025limits} use a fixed
threshold across filtering rounds. Our result gives a fixed-horizon guarantee
for repair-in-place dynamics under the stated monotonicity condition.
Thresholds may stay unchanged as accuracy rises; the tightening result requires
a consistent optimizer selection and does not hold for arbitrary tie-breaking.

\begin{table}[h]
  \caption{Gain in percentage points of the greedy threshold schedule over the best
  single threshold after five rounds ($p=0.3$, $q=0.1$, ROC curve $a=b^\gamma$,
  thresholds on a grid of 2{,}001 points).}
  \label{tab:schedulegap}
  \centering
  \small
  \begin{tabular}{lccc}
    \toprule
    ROC curve & $x_0=50\%$ & $x_0=70\%$ & $x_0=90\%$ \\
    \midrule
    $a=b^{0.25}$ (strong verifier) & 0.57 & 0.16 & 0.01 \\
    $a=b^{0.5}$ & 0.87 & 0.16 & 0.00 \\
    $a=b^{0.75}$ (weak verifier) & 0.18 & 0.18 & 0.00 \\
    \bottomrule
  \end{tabular}
\end{table}

\section{Proofs}
\label{app:proofs}

We give the written arguments in the order of the mathematical results, making
the intermediate calculations explicit where they explain how a hypothesis is
used. Table~\ref{tab:lean} records the scope of Lean verification; a written
derivation here does not extend that verification to the components marked
as written consequences or externally cited results.

\paragraph{Proof of Lemma~\ref{lem:binary}.}By the law of total
probability, $P(Y=1)=\alpha x+\beta(1-x)=\beta+(\alpha-\beta)x$. For the
composition, apply the lemma twice; the second application uses only $P(Y=1)$ and
the kernel of $Z$ given $Y$, which is valid because $Z\perp X\mid Y$. \qed

\paragraph{Proof of Theorem~\ref{thm:single}.}(a) Let $C^+$ denote the retained answer's correctness after one round. The
binary kernel has $P(C^+=1\mid C=1)=1-qb$, since a correct output becomes wrong
only if a break is proposed and accepted, and $P(C^+=1\mid C=0)=pa$. By A2 the kernel
is the same every round, and Lemma~\ref{lem:binary} gives
\begin{equation}
  x_{k+1}=(1-qb)x_k+pa(1-x_k)=\lambda x_k+pa.
  \label{eq:proof-fixed-recurrence}
\end{equation}

(b) To solve \eqref{eq:proof-fixed-recurrence}, use the fixed point from
\eqref{eq:loop-parameters}. Since $\xs(pa+qb)=pa$, we have
$\xs=\lambda\xs+pa$, and subtraction removes the constant term:
\[
  x_{k+1}-\xs=\lambda(x_k-\xs).
\]
Iterating this equality from $k=0$ yields
$x_k-\xs=\lambda^k(x_0-\xs)$, which is the claimed closed form.

(c) Subtracting consecutive closed-form values gives
\begin{equation}
  x_{k+1}-x_k=(1-\lambda)(\xs-x_k)
    =(1-\lambda)\lambda^k(\xs-x_0).
  \label{eq:proof-fixed-increment}
\end{equation}
Under A3, $1-\lambda$ and every power $\lambda^k$ are nonnegative. With
$\lambda\in[0,1]$, every increment has the sign of $\xs-x_0$ or is zero, so the
sequence is monotone; if $\lambda<1$, $\lambda^k\to0$.

(d) Subtract the initial accuracy from the closed form:
\[
  x_k-x_0=(\xs-x_0)(1-\lambda^k).
\]
Since $pa,qb\in[0,1]$ and $pa+qb>0$, we have $-1\le\lambda<1$ and
$\lambda^k\le|\lambda|^k\le1$ for every $k\ge0$. If $x_0\le\xs$, both factors
in the displayed difference are nonnegative, so $x_k\ge x_0$ at every budget,
without A3. Conversely, if $x_0>\xs$, then
$x_1-x_0=(1-\lambda)(\xs-x_0)<0$ because $1-\lambda=pa+qb>0$. \qed

\paragraph{Proof of Lemma~\ref{lem:convex}.}By
Remark~\ref{rem:loopkernel}, $L(y)=\lambda^ky+(1-\lambda^k)\xs$ with
$\lambda^k\in[0,1]$, a convex combination of two numbers that are both at least $z$.
\qed

\paragraph{Proof of Proposition~\ref{prop:stopping}.}The net value $V_K=x_K-cK$ has increments
$\Delta_K-c$, which decrease in $K$ because $\Delta_K=(\xs-x_0)(1-\lambda)\lambda^K$
with $\xs-x_0\ge0$ and $\lambda\in[0,1]$. With decreasing increments, $V$ increases
up to the first index whose increment is nonpositive and does not increase
afterwards, so that index maximizes $V$. Solving
$(\xs-x_0)(1-\lambda)\lambda^k\le c$ and dividing by $\ln\lambda<0$ gives the
formula. \qed

\paragraph{Proof of Proposition~\ref{prop:stopaccept}.}We track the running
correct and wrong masses as $u_k$ and $w_k$ and write $s_k$ for the mass that has
already stopped with a correct answer. A running correct answer remains active
and correct only when it is rejected and regenerated correctly; a running wrong
answer becomes active and correct when rejection is followed by a fix.
Consequently,
\begin{equation}
  \begin{aligned}
    u_{k+1}&=b(1-q)u_k+pa\,w_k,\\
    w_{k+1}&=bq\,u_k+a(1-p)w_k,\\
    s_{k+1}&=s_k+(1-b)u_k,
  \end{aligned}
  \label{eq:proof-active-masses}
\end{equation}
with $s_0=0$ and returned accuracy $\mathcal{A}_K=s_K+u_K$.

(a) Applying \eqref{eq:proof-active-masses} to consecutive budgets gives
\[
  \begin{aligned}
    \mathcal{A}_{K+1}-\mathcal{A}_K
      &=(s_{K+1}-s_K)+(u_{K+1}-u_K)\\
      &=(1-b)u_K+b(1-q)u_K+pa\,w_K-u_K\\
      &=pa\,w_K-qb\,u_K.
  \end{aligned}
\]
The increment therefore depends on the masses still running, rather than on
the correctness distribution of answers that have already stopped.

(b) Let $P_c=(1-b)(1-a+ap)/D$ and $P_w=(1-b)ap/D$. These are the probabilities of
eventually stopping with a correct answer from a running correct and from a running
wrong answer: they solve $P_c=(1-b)+b\bigl[(1-q)P_c+qP_w\bigr]$ and
$P_w=a\bigl[pP_c+(1-p)P_w\bigr]$. Hence $s_k+u_kP_c+w_kP_w$ does not depend on $k$,
and at $k=0$ it equals $\mathcal{A}_\infty$. So $\mathcal{A}_K-\mathcal{A}_\infty=u_K(1-P_c)-w_KP_w$, which lies in
$[-w_K,u_K]$ because $P_c,P_w\in[0,1]$. Finally
$u_{k+1}+w_{k+1}=bu_k+aw_k\le\max(a,b)(u_k+w_k)$.

(c) The active masses in \eqref{eq:proof-active-masses} evolve under the matrix
\[
  M=\begin{pmatrix}b(1-q)&pa\\bq&a(1-p)\end{pmatrix}.
\]
Its trace is $\tau$ and its determinant is $\delta$, while the invariant in (b)
expresses $e_K$ as a linear function of $(u_K,w_K)$. By the Cayley--Hamilton theorem the matrix
satisfies $M^2=\tau M-\delta I$, which gives the recurrence. The discriminant is
$\tau^2-4\delta=\bigl[b(1-q)-a(1-p)\bigr]^2+4abpq\ge0$, and a two-term linear
recurrence with distinct real roots is solved by a combination of $r_1^K,r_2^K$.
Substituting $K=0$ and $K=1$ into $e_K=c_1r_1^K+c_2r_2^K$ gives
$c_1+c_2=e_0$ and $c_1r_1+c_2r_2=e_1$.
These are two equations for the two unknown coefficients. When $r_1\ne r_2$,
their unique solution is
\[
  c_1=\frac{e_1-r_2e_0}{r_1-r_2},\qquad
  c_2=\frac{r_1e_0-e_1}{r_1-r_2}.
\]
Both powers $r_1^K$ and $r_2^K$ satisfy the characteristic recurrence. Their stated
linear combination agrees with $e_0,e_1$, so induction on consecutive values
proves the formula for every $K$. Lean verifies this induction and real-root
existence using $r_1=(\tau+\sqrt{\tau^2-4\delta})/2$ and
$r_2=(\tau-\sqrt{\tau^2-4\delta})/2$. The distinct-root
formula is not applied when the roots coincide.

(d) Subtracting $x_0$ from the stated expression for $\mathcal{A}_\infty$ gives
$\mathcal{A}_\infty-x_0=\bigl[(1-x_0)(1-b)pa-x_0\,qb\,(1-a)\bigr]/D$.
Because $D>0$, its numerator determines the break-even condition. If $a\ge b$, then
$x_0qb(1-a)\le(1-x_0)pa(1-a)\le(1-x_0)pa(1-b)$ whenever $x_0qb\le(1-x_0)pa$.
(e) Let $g_K=pa\,w_K-qb\,u_K$ be the increment from part (a). Substituting
\eqref{eq:proof-active-masses} expresses the next increment in either of two forms:
\[
\begin{aligned}
    g_{K+1}&=g_K\bigl[a(1-p)-bq\bigr]+bq(a-b)\,u_K\\
      &=g_K\bigl[b(1-q)-pa\bigr]+pa(a-b)\,w_K.
\end{aligned}
\]
If $a\ge b$ and $p+q\le1$, then $a(1-p)-bq\ge a(1-p-q)\ge0$, so by the first form
$g_K\ge0$ implies $g_{K+1}\ge0$. If $a\le b$, then $b(1-q)-pa\ge b(1-p-q)\ge0$, and
the second form gives that $g_K\le0$ implies $g_{K+1}\le0$. \qed

\paragraph{Proof of Theorem~\ref{thm:chain}.}(a) Under A1 each node is a binary kernel on its parent's post-loop correctness,
and under A2 each loop is a binary kernel on its node's correctness
(Remark~\ref{rem:loopkernel}). We can therefore apply Lemma~\ref{lem:binary}
successively along the chain without carrying the earlier outputs separately.
If two maps have forms $r x+t$ and $u x+w$, their composition is
$u(r x+t)+w=(ur)x+(ut+w)$, so its slope is the product of their slopes.
Induction over the node and loop maps proves part (a).

(b) To isolate one loop's effect, keep the prefix through node $v$ unchanged and
write $G$ for the composition of all subsequent node maps. By part (a), $G$ has
slope $\prod_{m>v}s_m$, and hence
\begin{equation}
  G(y)-G(x)=\Bigl(\prod_{m>v}s_m\Bigr)(y-x).
  \label{eq:proof-downstream-gain}
\end{equation}
Substituting $y=L_v(x^\emptyset_v)$ and $x=x^\emptyset_v$ gives exactly the gain
in part (b). This calculation also explains why the sign of a local improvement
need not be preserved by the rest of the chain.

(c) Let $y_j$ and $\tilde y_j$ be node $j$'s pre- and post-loop accuracies in the
looped chain. Our induction compares each node with its plain-DAG accuracy,
not with the accuracy before adding another loop: we show
$\tilde y_j\ge x^\emptyset_j$. Before the first
loop the two chains coincide. At a loop node $j$, $y_j\ge x^\emptyset_j$ by
induction and $\xs_j\ge x^\emptyset_j$ by hypothesis, so
$\tilde y_j=L_j(y_j)\ge x^\emptyset_j$ by Lemma~\ref{lem:convex}. At a node $j$
after the first loop, $s_j\ge0$, so $g_j$ is nondecreasing and
$y_j=g_j(\tilde y_{j-1})\ge g_j(x^\emptyset_{j-1})=x^\emptyset_j$. At $j=n$,
$\mathcal{A}^S\ge \mathcal{A}^\emptyset$.
(d) By (b), the gain has the sign of $\prod_{m>v}s_m$.
(e) Example~\ref{ex:interference}. \qed

\begin{lemma}[Looped node kernel]
\label{lem:looped}
Under Assumptions~\ref{ass:a1} and~\ref{ass:a2}, placing a loop on node $v$
replaces $h_v$ by $\tilde h_v=L_v\circ h_v$,
and the looped system is again a Bayesian network on $G$.
\end{lemma}

\begin{proof}
Conditioning on the parents' configuration $c$, pre-loop correctness is
Bernoulli$(h_v(c))$. By A2 the loop acts as one binary kernel independent of
everything else given the pre-loop state, so by Lemma~\ref{lem:binary} post-loop
correctness given $c$ is Bernoulli$(L_v(h_v(c)))$. By A1 downstream nodes depend on
$v$ only through post-loop correctness, so the factorisation along $G$ is
preserved.
\end{proof}

\paragraph{Proof of Theorem~\ref{thm:dag}.}Let $\tilde h_v=L_v\circ h_v$ for
$v\in S$ and $\tilde h_v=h_v$ otherwise; by Lemma~\ref{lem:looped} the looped system
is the Bayesian network with kernels $\tilde h$. For a configuration $c$ of nodes
$1,\dots,v$, let $V_v(c)$ be the expectation of $f(C)$ given $C_{1..v}=c$ under the
plain law, and $\tilde V_v(c)$ the same under the looped law. By the chain rule,
$V_n=f$ and
\[
  V_{v-1}(c)=\bigl(1-h_v(c)\bigr)V_v(c,0)+h_v(c)\,V_v(c,1),
\]
where $h_v(c)$ reads only the parents of $v$; likewise for $\tilde V$ with
$\tilde h_v$.
\emph{Monotonicity.} If $V_v$ is nondecreasing, so is $V_{v-1}$: for $c\le c'$,
\begin{align*}
  V_{v-1}(c)&\le\bigl(1-h_v(c)\bigr)V_v(c',0)+h_v(c)V_v(c',1)\\
  &\le\bigl(1-h_v(c')\bigr)V_v(c',0)+h_v(c')V_v(c',1)=V_{v-1}(c'),
\end{align*}
using $h_v(c)\le h_v(c')$ (A4) and $V_v(c',1)\ge V_v(c',0)$. The same holds for
$\tilde V$ when the looped kernels are monotone, but that property is not needed
for the comparison below.
\emph{Domination.} If $V_v\le\tilde V_v$, then
\begin{align*}
  V_{v-1}(c)&\le\bigl(1-\tilde h_v(c)\bigr)V_v(c,0)+\tilde h_v(c)V_v(c,1)\\
  &\le\bigl(1-\tilde h_v(c)\bigr)\tilde V_v(c,0)+\tilde h_v(c)\tilde V_v(c,1)
  =\tilde V_{v-1}(c).
\end{align*}
The first step uses $V_v(c,1)\ge V_v(c,0)$ and $\tilde h_v(c)\ge h_v(c)$.
The second uses the induction hypothesis and $\tilde h_v(c)\in[0,1]$.
Kernel non-harm is trivial for $v\notin S$; for $v\in S$,
it follows from Lemma~\ref{lem:convex} with $y=z=h_v(c)$ because
$\xs_v\ge h_v(c)$. At $v=0$,
$E f(C^\emptyset)=V_0\le\tilde V_0=E f(C^S)$. This holds for every nondecreasing $f$,
which is stochastic dominance; take $f(C)=C_n$ for accuracy. The Lean proof defines
the law by the same chain rule. Because the comparison uses
only plain continuations, it also applies to input-dependent looped kernels that
are pointwise no smaller but need not be monotone. \qed

\paragraph{Proof of Corollary~\ref{cor:segment}.}Retain the vertices outside $i,\dots,j$ and represent the whole segment by $j$.
External edges are unchanged; edges into any segment vertex are redirected to
$j$; only $j$ can have edges out of the segment. An entering edge starts at a
vertex earlier than its original target, which is at most $j$, and an exiting
edge ends after $j$. Thus the retained numbering is topological and the
contracted graph is acyclic.

By A1 the segment's terminal correctness depends only on its external parent
inputs after its internal vertices are summed out. Define its kernel as the
conditional expectation of $\mathbf 1\{C_j=1\}$. Downstream kernels and the metric
are invariant to the deleted internal outputs when the retained outputs agree.
Summing the segment's law therefore replaces its execution by a single Bernoulli
draw with parameter $h_{ij}(c)$, preserving the entire retained-output law.
The monotonicity step of Theorem~\ref{thm:dag} shows that $h_{ij}$ is nondecreasing
in its inputs and lies in $[0,1]$.

A2--A3 apply to the contracted loop at each fixed input configuration. By
Lemma~\ref{lem:convex}, $h_{ij}(c)\le\xs_{ij}(c)$ makes the looped kernel at least
the plain one. The corrected dominance argument above then applies without
requiring input-dependent looped kernels to be monotone. In a chain, the segment
is a composition of affine maps. The Lean construction checks both the retained
graph and the equality of its output law with the original execution. \qed

\paragraph{Proof of Corollary~\ref{cor:stoploops}.}(a) The recurrences in the proof of Proposition~\ref{prop:stopaccept} are linear in
the start $(u_0,w_0,s_0)=(y,1-y,0)$, so every quantity at input $y$ is $y$ times its
value at $y=1$ plus $1-y$ times its value at $y=0$; in particular so is $\mathcal{A}_K=L_K(y)$.
(b) Order the states from best to worst: stopped correct, running correct, running
wrong, stopped wrong, and track the cumulative masses $F_1=s_k$, $F_2=s_k+u_k$ and
$F_3=s_k+u_k+w_k$. One round gives
\[
  F_1'=bF_1+(1-b)F_2,\qquad F_2'=bqF_1+(1-bq-ap)F_2+apF_3,\qquad F_3'=(1-a)F_2+aF_3,
\]
with nonnegative coefficients when $ap+bq\le1$. Starting from $y\le y'$ gives
$(0,y,1)\le(0,y',1)$ coordinatewise, the order is kept every round, and
$\mathcal{A}_K=F_2$. The same recursion keeps $F_1\ge0$ and $F_3\le1$, so $\mathcal{A}_K\in[0,1]$.
(c) The induction in the proof of Theorem~\ref{thm:chain}(c) uses only that each
loop map is nondecreasing and does not lower the plain accuracy: if
$y\ge x^\emptyset_v$, then $L(y)\ge L(x^\emptyset_v)\ge x^\emptyset_v$.
(d) The proof of Theorem~\ref{thm:dag} needs only that each looped kernel lies in
$[0,1]$ and is at least the plain kernel at every configuration.
(e) $\mathcal{A}_1-\mathcal{A}_0=ap(1-y)-bqy$, which is nonnegative iff $y\,bq\le(1-y)ap$.
When $ap+bq>0$ this is equivalent to $y\le ap/(ap+bq)$. If it is, then by
Proposition~\ref{prop:stopaccept}(e) every later round also helps, so $\mathcal{A}_K\ge \mathcal{A}_0=y$
for all $K$; conversely take $K=1$. \qed

\paragraph{Proof of Theorem~\ref{thm:mixture}.}(a) Each $x_{k,j}$ is nondecreasing by Theorem~\ref{thm:single}(c, d), and a
nonnegative combination of nondecreasing sequences is nondecreasing.
(b), two types. $\Delta X_k=\lambda_2^k(c_1r^k+c_2)$ with $r=\lambda_1/\lambda_2>0$;
the positive factor $\lambda_2^k$ does not affect signs, and $c_1r^k+c_2$ is monotone
in $k$, so it changes sign at most once.
(b), general $m$. Say that a sequence $d$ changes
sign $r$ times if there are $k_0<\dots<k_r$ with $d(k_{i-1})d(k_i)<0$. The argument
uses two observations: dividing by a positive sequence preserves sign changes,
and if $e$ changes sign $r+1$
times, its differences $e_{k+1}-e_k$ change sign at least $r$ times: between
$k_{i-1}$ and $k_i$ the total change $e(k_i)-e(k_{i-1})$ has the sign of $e(k_i)$, so
some single step in between has that sign, and these signs alternate. Now let
$\lambda_1$ be the smallest base and $e_k=\Delta X_k/\lambda_1^k=
\sum_jc_j(\lambda_j/\lambda_1)^k$. Its differences are
$\sum_{j\ge2}c_j(\lambda_j/\lambda_1-1)(\lambda_j/\lambda_1)^k$, an exponential sum
with positive bases and one term fewer. One term never changes sign, so by
induction on $m$ the differences change sign at most $m-2$ times, and $\Delta X$ at
most $m-1$ times. For the sharper bound, first ignore zero coefficients and group
equal bases by summing their coefficients. Grouping cannot increase sign variation
in the original ordered coefficient list. If all remaining coefficients have one
sign, the sum has no sign changes. Otherwise choose $\rho>0$ strictly between the
bases of the first two sign blocks. Differencing the sum divided by $\rho^k$
replaces each coefficient by $c_j(\lambda_j/\rho-1)$ and each base by
$\lambda_j/\rho$. Only the first sign block flips, so the first two blocks merge
and coefficient variation decreases by one. The discrete Rolle step transfers
any excessive variation of the original sum to its differences. Induction on
coefficient variation proves the bound. Lean verifies the grouping inequality
and the induction, including zero coefficients and equal bases.
(c) Example~\ref{ex:mixture}; the realising rates are $pa=0.63,qb=0.07$ and
$pa=qb=0.025$.
(d) Aggregate accuracy $\sum_jw_jx_{K_j,j}$ is a sum of terms each depending on one
$K_j$, so it is maximized term by term; by Theorem~\ref{thm:single},
$x_{K,j}$ is nonincreasing in $K$ if $x_{0,j}>\xs_j$ and nondecreasing otherwise.
\qed

\paragraph{Derivation of Remark~\ref{rem:cost-routing}.}
For a positive per-round cost, $x_{0,j}\ge\xs_j$ makes every net increment negative,
so zero rounds are optimal. If $x_{0,j}<\xs_j$ and $0<\lambda_j<1$, net increments
decrease to a negative limit. The first nonpositive one identifies the peak of
net value. A cap before that peak selects the cap; a cap after it selects the
peak, giving $\min(\bar K,K_j^\star)$. If $\lambda_j=0$, the only possibly
beneficial increment is the first, of size $\xs_j-x_{0,j}-c$. This gives the stated
zero-or-one-round rule and also covers $\bar K=0$. The clipping and boundary-case
argument is written; the underlying decreasing-increment optimality is verified
in Lean. \qed

\paragraph{Proof of Corollary~\ref{cor:noisyrouting}.}Assume the prediction depends on the task only
through its type, so it is independent of the loop's outcome given the type. A task of
true type $j$ is predicted as $t$ with probability $\pi_{jt}$, then gets $K_t$ rounds
and is correct with probability $x_{K_t,j}$. Aggregate accuracy is therefore
$\sum_jw_j\sum_t\pi_{jt}x_{K_t,j}$. Exchanging the sums gives $\sum_tV_t(K_t)$ with
$V_t(K)=\sum_jw_j\pi_{jt}x_{K,j}$. Each term depends on one $K_t$, so the sum is
maximized term by term, as in (d). The per-round change of $V_t$ is
$\sum_jw_j\pi_{jt}(1-\lambda_j)(\xs_j-x_{0,j})\lambda_j^K$ by
Theorem~\ref{thm:single}, an exponential sum with at most $m$ terms and positive
bases, so by (b) it changes sign at most $m-1$ times. \qed

\paragraph{Proof of Proposition~\ref{prop:pooled}.}(a) Apply Theorem~\ref{thm:chain}(c) to each type and
sum with the nonnegative weights. (b) Three rounds per loop. Type 1: $x_1=0.2$, node
2 maps $y$ to $0.35+0.5y$, loop at node 1 with $\xs=0.8$, $\lambda=0.45$, loop at
node 2 with $\xs=0.65$, $\lambda=0.4$. Type 2: $x_1=0.95$, node 2 maps $y$ to
$0.05+0.85y$, loops with $\xs=0.7$, $\lambda=0.5$ and $\xs=0.55$, $\lambda=0.8$.
Final accuracy for no loop, loop 1, loop 2 and both is $0.45$, $0.7227$, $0.6372$,
$0.6547$ for type 1 and $0.8575$, $0.6716$, $0.7074$, $0.6122$ for type 2; the
averages are $0.65375$, $0.69711$, $0.67232$, $0.63345$. Type 1 passes both checks
($0.2\le0.8$, $0.45\le0.65$) and its loops interfere as in
Example~\ref{ex:interference}; type 2 fails both ($0.95>0.7$, $0.8575>0.55$), and
both loops together hurt it more than either alone. The Lean proof evaluates all
four pooled accuracies exactly. \qed

\paragraph{Proof of Theorem~\ref{thm:bias}.}(a) By Theorem~\ref{thm:chain}(b) type $j$'s final gain
is $I_j\Delta_j$; expand $\sum_jw_j(I_j-\bar I)(\Delta_j-\bar\Delta)$ using
$\sum_jw_j=1$. (b) The assumption $0<\bar z<1$ makes both conditioning events
positive. By Bayes' rule over types,
$P(C_n=1\mid C_v=1)=\sum_jw_jz_j(c_j+I_j)/\bar z$ and
$P(C_n=1\mid C_v=0)=\sum_jw_j(1-z_j)c_j/(1-\bar z)$. Write
$\sum_jw_jz_jc_j=\bar z\bar c+\mathrm{Cov}_w(z,c)$ and
$\sum_jw_jz_jI_j=\bar z\bar I+\mathrm{Cov}_w(z,I)$ and simplify. (c) Weighted
Chebyshev: for similarly ordered $a$ and $b$,
$2\bigl(\sum_jw_ja_jb_j-\bar a\bar b\bigr)=\sum_i\sum_jw_iw_j(a_i-a_j)(b_i-b_j)\ge0$.
Applied to $I$ and $-\Delta$ it gives $\mathrm{Cov}_w(I,\Delta)\le0$, the first
inequality. Applied to $(z,c)$ and $(z,I)$ it makes both covariances in (b)
nonnegative, so $\hat I\ge\bar I$; multiply by $\bar\Delta\ge0$. \qed

\paragraph{Proof of Proposition~\ref{prop:robust}.}Let $\mathcal H_{v-1}$ be the real history before node $v$, including hidden
information, and let $\mathcal F_{v-1}$ be generated by the preceding correctness
indicators. Then $\mathcal F_{v-1}\subseteq\mathcal H_{v-1}$. The assumption bounds
$P(C_v=1\mid\mathcal H_{v-1})$ within $\varepsilon_v$ of the model kernel
$h_v(c)$. Since $h_v(c)$ is measurable in $\mathcal F_{v-1}$, the tower property
and monotonicity of conditional expectation give
\[
  \left|P(C_v=1\mid\mathcal F_{v-1})-h_v(c)\right|\le\varepsilon_v
  \quad\text{almost surely}.
\]
The kernels on null correctness prefixes can be assigned the model values
without changing the real law. The chain rule therefore represents the actual
observable law using kernels $h'_v$ that may read every earlier correctness
indicator, without a Markov assumption on the real process.

Build the conditional expectations $V$ (model) and $V'$ (real) backwards as in
the proof of Theorem~\ref{thm:dag}.
Writing superscripts for the value of $C_v$,
\[
  V_{v-1}-V'_{v-1}=(1-h_v)\bigl(V_v^0-V_v'^0\bigr)+h_v\bigl(V_v^1-V_v'^1\bigr)
  +(h_v-h'_v)\bigl(V_v'^1-V_v'^0\bigr).
\]
The first two terms are a convex combination of differences bounded by induction,
and the last is at most $\varepsilon_v$ in absolute value because $V'$ takes values
in $[0,1]$. More explicitly, the induction hypothesis bounds either continuation
error by the sum of the remaining node errors, while
$|V_v'^1-V_v'^0|\le1$ bounds the contribution from changing the current kernel.
Thus each backward step adds at most $\varepsilon_v$, and at the initial state
the bound is $\sum_v\varepsilon_v$. The measure-backed Lean proof constructs the
actual observable law on an arbitrary probability sample space and verifies the
conditional-averaging and backward-induction steps, including null prefixes.
For the second claim, apply the bound to each real system and
its model. The real looped expectation is at least the looped model expectation
minus $\sum_v\tilde\varepsilon_v$; Theorem~\ref{thm:dag} orders the two model
expectations, and the plain model expectation is at least the real plain
expectation minus $\sum_v\varepsilon_v$. Combining these inequalities gives the
stated comparison. \qed

\paragraph{Proof of Proposition~\ref{prop:interact}.}Downstream of $v$
the chain is a composition of the node maps (slopes $s_m$) and loop maps (slopes
$\lambda_m^{k_m}$ for $m\in S$); the slope of the composition is the product. The
absolute value of this product weakly decreases when downstream loop factors in
$[0,1]$ are added or reduced; its signed value also weakly decreases when it is
nonnegative. If an upstream loop increases its post-loop accuracy at the current
configuration, nonnegative intervening node and loop slopes propagate a
nonnegative change to the downstream starting accuracy $y$. Under A3, the local
gain $(\xs_v-y)(1-\lambda_v^{k_v})$ is nonincreasing in $y$ because its slope is
$-(1-\lambda_v^{k_v})\le0$. This argument does not assert that an upstream loop
always improves its output when other loops are already present. \qed

\paragraph{Proof of Proposition~\ref{prop:notsubmodular}.} With three rounds at node 1, node 1's accuracy is
$0.95-0.25\cdot0.7^3=0.86425$, so node 2's pre-loop accuracy is
$y_2=0.1+0.85\cdot0.86425=0.8346125$, above its limit $\xs_2=0.8$. By
Theorem~\ref{thm:single}, the $k$-th round at node 2 changes final accuracy by
$-(y_2-\xs_2)(1-\lambda_2)\lambda_2^{k-1}=-0.0103838\cdot0.7^{k-1}$: the first two
gains are $-0.0104$ and $-0.0073$. The gains are negative and shrink in size, so the marginal gain
increases. \qed

\paragraph{Proof of Theorem~\ref{thm:submodular}.}Write $y_v(k)$
and $z_v(k)$ for node $v$'s pre- and post-loop accuracy, so
$z_v=\xs_v-(\xs_v-y_v)\lambda_v^{k_v}$ and $y_{v+1}=\beta_{v+1}+s_{v+1}z_v$. By
induction on $v$, $z_v$ is nondecreasing and DR-submodular in $k$ and does not
depend on $k_u$ for $u>v$. An affine map with slope $s\ge0$ preserves the first two
properties. At the loop of node $v$, monotonicity holds because both
$\xs_v-y_v\ge0$ and $\lambda_v^{k_v}$ shrink as $k$ grows. One more round at $v$
gains $(\xs_v-y_v(k))(1-\lambda_v)\lambda_v^{k_v}$, and both factors are
nonnegative and nonincreasing in $k$ because $y_v$ does not depend on $k_v$ and is
nondecreasing. One more round at an upstream node $i<v$ gains $\lambda_v^{k_v}$ times
the gain in $y_v$, again a product of two nonnegative nonincreasing factors, the
second by induction. Rounds after $v$ do not change $z_v$. The approximation
guarantee applies to $F(k)-F(0)$, which is nonnegative, nondecreasing and
DR-submodular under the separately stated algorithmic assumptions
\citep{soma2015lattice}. At unlooped nodes one may set $\lambda_v=1$ and
$\xs_v=1$: the artificial limit has no effect and bounds every probability-valued
input. \qed

\paragraph{Proof of Corollary~\ref{cor:cardinality}.}Theorem~\ref{thm:submodular} and normalization make $G$ nonnegative, nondecreasing,
and DR-submodular. A maximizing marginal exists because the set of nodes is finite.
Write $\Delta_v(z)=G(z+\mathbf e_v)-G(z)$ and $\Delta_{\max}(z)=\max_v\Delta_v(z)$.
Adding the units of a feasible comparator $k$ one at a time and using diminishing
returns gives
\[
  G(k)-G(z)\le G(z+k)-G(z)
    \le\sum_vk_v\Delta_v(z)\le B\Delta_{\max}(z).
\]
The first inequality uses monotonicity, and the last uses $\Delta_{\max}(z)\ge0$.
If $z_t$ is the greedy vector after $t$ rounds, this implies
\[
  G(k)-G(z_{t+1})\le(1-1/B)\bigl(G(k)-G(z_t)\bigr).
\]
Induction from $z_0=0$ yields the finite-budget bound. Finally,
$1-1/B\le e^{-1/B}$ gives $(1-1/B)^B\le e^{-1}$ and hence the constant bound.
Each iteration adds exactly one unit, so $z_B$ is feasible. Lean verifies the
telescope, greedy selection, feasibility, induction, and exponential inequality.
This proves the exact unit-cost result, not the externally cited algorithms. \qed

\paragraph{Proof of Theorem~\ref{thm:verifier}.}(a) $x_0\le pa/(pa+qb)\iff x_0(pa+qb)\le pa\iff x_0qb\le(1-x_0)pa$; divide by
$a\,q\,x_0>0$.
(b) Substitute $a=v$, $b=1-v$ and take reciprocals of positive numbers:
$\frac{v}{1-v}\ge\frac{q}{p}\cdot\frac{x_0}{1-x_0}$; take logarithms, and invert
the logit with $\sigma$.
(c) $v^\star$ is $\sigma$ applied to a function strictly increasing in $x_0$ and in
$\ln(q/p)$. \qed

\paragraph{Proof of Proposition~\ref{prop:nodereq}.}The first
round changes node $i$'s accuracy by $(1-x_i)p_iv-x_iq_i(1-v)
=v\bigl[(1-x_i)p_i+x_iq_i\bigr]-x_iq_i$, and final accuracy by $I_i$ times that
(Proposition~\ref{prop:interact}). Requiring this to be at least $c$ and dividing by
$I_i>0$ and by $(1-x_i)p_i+x_iq_i>0$ gives the bound. \qed

\paragraph{Proof of Theorem~\ref{thm:certificate}.}$\Delta$ is
multilinear with $\partial_p\Delta=(1-x_0)a\ge0$, $\partial_a\Delta=(1-x_0)p\ge0$,
$\partial_q\Delta=-x_0b\le0$, $\partial_b\Delta=-x_0q\le0$ and
$\partial_{x_0}\Delta=-(pa+qb)\le0$ on the unit cube. On the event that all five
interval statements hold, moving one coordinate at a time from the true value to
the interval endpoint does not increase $\Delta$, so
$\Delta(\text{true})\ge\Delta(p_{lo},q_{hi},a_{lo},b_{hi},x_{0,hi})\ge0$, and
Theorem~\ref{thm:single}(d) applies when $pa+qb>0$, without requiring A3.
If $pa+qb=0$, nonnegative rates force $pa=qb=0$, so the recurrence is the
identity and every budget returns the baseline accuracy.
Each of the five interval statements fails with probability at most $\delta'$,
so the union bound gives a simultaneous coverage probability of at least
$1-5\delta'$, without requiring independence between the intervals. On this
coverage event, a nonnegative endpoint margin therefore certifies the true
non-harm condition. \qed

\paragraph{Proof of Theorem~\ref{prop:roc}.}(a) The maximum exists because $F$ is continuous on the compact set $[0,1]$. Under
the hypothesis, $F(\cdot,b)$ is nondecreasing for every $b$. If $x_k^g\ge x_k^\pi$,
then $x_{k+1}^g=\max_bF(x_k^g,b)\ge F(x_k^g,b_k^\pi)\ge F(x_k^\pi,b_k^\pi)=x_{k+1}^\pi$.
(b) For $b'>b$ and $x'>x$,
$[F(x',b')-F(x',b)]-[F(x,b')-F(x,b)]=-(x'-x)[p(R(b')-R(b))+q(b'-b)]\le0$, so $F$
has decreasing differences, the structure underlying monotone optimization
\citep{topkis1978minimizing}. To see the selection directly, let $b$ and $b'$ be
the smallest maximizers at $x$ and $x'$. They exist since each argmax set is
nonempty and compact. If $b<b'$, decreasing differences and optimality at $x$
give $F(x',b')-F(x',b)\le F(x,b')-F(x,b)\le0$. Thus $b$ is also optimal at $x'$,
contradicting the minimality of $b'$. Hence $b'\le b$ and this selection is
nonincreasing; arbitrary tie-breaking need not be. Lean verifies compact-interval
existence, smallest-optimizer selection, and its antitonicity. In the differentiable, strictly concave, interior
case with $(1-x)p>0$, the first-order condition
$(1-x)pR'(b)-xq=0$ gives the formula; its right-hand side increases in $x$ while $R'$
decreases, so $b^\star$ decreases in $x$. The verified interior derivative identity
uses only differentiability and local optimality; strict concavity is not needed
for that necessary condition. \qed

\section{Error injection and mutation}
\label{app:injection}
The arithmetic fixtures use integer states with exactly units, cash, and revenue.
Offline keys are computed by deterministic operations rather than by a model judge.
Booleans, extra/missing fields, and malformed JSON are not valid states under the
scoring schema. Amounts are abstract integer units, not an independently reviewed
accounting standard.

Same-start V2 retains an initial generated trajectory and creates edited
copies under three named interventions: cash-plus-one, units-sign, and malformed
output. Edits are deterministic and do not consult private keys during branching,
and the same edited trajectory starts keep, validation, and consensus. Because only a
saved intermediate is edited, later saved states need not reflect that edit; an
intermediate error can coexist with a correct terminal answer. We report repair of
edited nodes separately from terminal improvement and from damage to other
initially correct nodes.

The placement pilot calibrates on controlled correct and perturbed parent
configurations, with fixed right/wrong candidate probes and repeated checks.
Natural trajectories, forced regeneration diagnostics, and planted probes have
different sampling distributions, so we distinguish them in the analysis. Fit and
prediction depend on transporting these measured kernels to held-out generations;
the pilot's perfect accuracy leaves that transport assumption untested.

\section{Pipelines, prompts, and compute}
\label{app:compute}
\textbf{Controlled tool-call inputs and compute.} Each task contained a chain,
parallel, or diamond graph of 3--6 tool-call nodes, twelve function schemas,
natural-language arguments, hidden gold calls, and references such as
\texttt{\$n0.result}. The live model received the available schemas, a
step-specific instruction, and the task request, and returned JSON for generation,
checking, revision, or end-to-end blame. Across the controlled study, 2,438
calls completed without failure: 987,924 prompt tokens and 91,346 completion
tokens were recorded, with 2.1 seconds mean latency and 24.7 seconds maximum
latency. The held-out sample contained 60 tasks and used paired policy
comparisons; mean logical calls per task ranged from 5.33 for one-pass to 14.08 for the
most heavily checked scenario.

\paragraph{Shared responses and perturbations.}
The implementation caches requests by stage, task, node and sample or candidate
identity, not by policy or perturbation condition. Identical requests therefore
reuse the same response. A policy still spends one logical call whenever it
generates, checks or revises; the shared executor makes a physical request only
on a cache miss. The aggregate request/token accounting is not the sum of the
policy logical-call counts and does not establish independently sampled arms.

Faults are applied deterministically after the model replies. Fresh generations use a
generation-error probability, feedback revisions a separate repair-failure
probability, and checker verdicts separate miss and false-alarm probabilities.
Offline gold labels construct wrong calls and identify which verdicts to flip;
the underlying generation, checker and revision prompts do not receive the gold
calls. Generation and repair faults are separate interventions, so these
comparisons characterize the specified mechanisms rather than isolating the
causal effect of feedback. Matched loop and unrolled-DAG policies use equivalent
logic and shared responses; their equality is an implementation consistency check.

The recorded generator/checker model identifier is \texttt{gpt-5.5-2026-04-24}. In
the three-policy generated-task run, runtime request traces record a
32,768-output-token cap in every arm, overriding definition-level values of 3,000
or 4,096. The settings below describe the executed requests. Arithmetic tasks
use temperature 0, while document and keyed-chain tasks use 0.7. The 17-step
and same-start V2 studies use temperature 0.7 and a 32,768-output-token cap; the
three-step placement pilot uses 1,024. GSM8K uses temperature 0.7 and a
4,096-output-token cap per invocation. Caps are not realized tokens or matched
compute, and recording a model identifier does not guarantee immutable provider
behavior or sampling independence.

\begin{table}[h]
  \caption{Recorded execution costs, not total billing. Policy subtotals overlap;
  some judging, development probes and failed-request usage are excluded.
  Workflow seconds and request seconds measure different quantities.}
  \label{tab:costs}
  \centering
  \footnotesize
  \begin{tabular}{>{\raggedright\arraybackslash}p{4.2cm}rr>{\raggedright\arraybackslash}p{4.6cm}}
    \toprule
    Study / policy & Calls & Recorded tokens & Usage qualification \\
    \midrule
    Generated tasks: single pass & 162 & 50,014 & 34,100 input + 15,914 output; 356.055 workflow s \\
    Generated tasks: end validation & 205 & 83,511 & 59,842 input + 23,669 output; 493.246 workflow s \\
    Generated tasks: every-step validation & 326 & 182,202 & 137,483 input + 44,719 output; 884.654 workflow s \\
    Generated tasks: earlier repetition 1 single pass / end & 162 / 202 & 49,866 / 81,986 & Recorded totals; separate two-policy run \\
    Generated tasks: earlier repetition 2 single pass / end & 148 / 191 & 46,408 / 79,052 & Scheduled-task failures retained in denominators \\
    17-step tasks: all three policies & 2,075 & 1,143,161 & Retained trials only; archived attempts incomplete \\
    Same-start V1 evaluation & 416 & 242,038 & Reported complete \\
    Same-start V2 evaluation & 1,429 & 903,679 & Known usage incomplete; not a full cost total \\
    Placement calibration & 624 & 204,287 & Reported complete \\
    Placement evaluation & 288 & 79,389 & Reported complete \\
    GSM8K one pass & 100 & 23,688 & 11,370 input + 12,318 output \\
    GSM8K sampling & 300 & 68,941 & 34,110 input + 34,831 output \\
    GSM8K refinement & 200 & 52,344 & 26,164 input + 26,180 output \\
    GSM8K validation & 200 & 46,870 & 25,788 input + 21,082 output \\
    GSM8K total & 800 & 191,843 & 97,432 input + 94,411 output; all requests have usage \\
    Controlled tool-call study: shared-request total & 2,438 & 1,079,270 & 987,924 input + 91,346 output; unique physical requests, not a sum of logical policy calls \\
    \bottomrule
  \end{tabular}
\end{table}

\textbf{Statistics and denominators.} Uncertainty for the 17-step tasks resamples the 12
tasks, keeping their two repeats together, using 20,000 bootstrap draws; the
descriptive 95\% interval is 0 to 12.5 percentage points and the exploratory
sign-flip $p$-value is 1.0. GSM8K uses 2,000 paired-task bootstrap draws on 100
questions; identical correctness vectors produce a $[0, 0]$ empirical difference
interval, not an equivalence finding. Generated-task ceilings and the placement
pilot are descriptive; intermediate repair/damage counts are not independent task
samples. Official GSM8K keys remain unchanged after post-hoc reference inspection.

The simulation's power heuristic uses $2.8\sqrt{d/N}$ for task-level discordance
fraction $d$, approximating a two-sided 5\% test with 80\% power. It is not a
sample-size-only threshold or a multiplicity-adjusted guarantee for the live
comparisons. We report the controlled live comparisons descriptively, without
a fixed detectability threshold or a significance claim.

\textbf{LLM usage.} Language models generate workflow outputs, check candidates,
and produce sampling and refinement baselines. We also used LLM assistance for
drafting, editing, and code.

\textbf{Study accounting.} Archived infrastructure attempts have incomplete
usage and are excluded from the retained accuracy trials. Earlier
two-policy repetitions, the three-policy generated-task run, and the
17-step evaluation are distinct studies and are not pooled.

The 17-step task accuracy estimates describe the retained trials, not success
over all initial attempts. Excluding unknown request usage from measured cost
does not by itself justify excluding an attempt from an accuracy denominator.

\paragraph{Reproduction commands.}
The Lean artifact can be checked without model calls using
\texttt{lake -d paper/lean\_theory build}. The controlled-study report command
\texttt{python -m factcheck.bfcl\_live report STUDY} reads saved evaluation
records and computes policy summaries without new model calls. The study
configuration, calibration and frozen predictions determine the evaluation;
request identities preserve shared-response pairing across policies.

\section{Detailed Lean verification coverage}
\label{app:lean-coverage}

Lean checks that the encoded conclusions follow from their hypotheses.
Their applicability to real workflows depends on empirical assessment of those
hypotheses; Section~\ref{sec:estimation} explains how to estimate the relevant rates.

\paragraph{Artifact.} The proofs are a Lake project on Lean~4.35.0
\citep{demoura2021lean4} and mathlib4 at tag \texttt{v4.35.0}, with manifest
commit \nolinkurl{56a005855ea17e0b0958f73ec801ae140b0a1679}.
The library citation \citep{mathlib2020} describes its Lean~3 predecessor.
The artifact covers single-loop dynamics, stopping at acceptance, verifier
requirements, certificates, chains, placement, DAGs, hidden histories, mixtures,
and sign changes. Algebraic results are proved over ordered fields; real-root,
calculus, probability-measure, and exponential-bound extensions use the reals.
The worked algebraic counterexamples are checked by exact rational arithmetic.
The project contains no admitted proofs or custom axiom declarations. Its axiom
audit reports only Lean's standard foundations for extensionality, classical
choice, and quotients.

These foundational axioms are distinct from A1--A4. The encoded model uses
specified conditional kernels, homogeneous loop transitions, and explicit
nonnegativity and monotonicity hypotheses. Proving a theorem about that model
does not prove conditional independence, kernel stability, or constant rates in
a real workflow.

\paragraph{Verification scope.} Most results reduce to statements about
affine maps on $[0,1]$ once the law of total probability for binary variables
(Lemma~\ref{lem:binary}) is applied; those are fully formalized.
The single-loop baseline non-harm criterion is verified for all valid binary
transition rates with positive total flow, including oscillating loops; A3 is
retained for round-to-round monotonicity and the monotone-map composition results.
Theorem~\ref{thm:dag} is formalized for binary correctness, with the law of the
network defined by the chain rule in topological order; its graded-outcome version
is future work. Verified extensions now include real-root existence and the
distinct-root formula in Proposition~\ref{prop:stopaccept}(c), the coefficient-sign
bound in Theorem~\ref{thm:mixture}(b) with zero coefficients and equal bases, and
optimizer existence, consistent smallest-optimizer selection, and the interior
derivative identity in Theorem~\ref{prop:roc}.

Corollary~\ref{cor:segment} is checked through an explicit retained-vertex DAG:
contraction preserves acyclicity, parent dependence, and the retained-output law
under the stated contiguous-segment and single-exit conditions.
Proposition~\ref{prop:robust} is verified for arbitrary probability sample spaces
under measurable binary decisions and uniform full-history conditional error
bounds. Applying either result requires empirical assessment of its conditions.

Corollary~\ref{cor:cardinality} verifies exact unit-cost greedy allocation on a
finite set of nodes without coordinate caps. The decreasing-threshold,
knapsack, and polymatroid guarantees cited from \citet{soma2015lattice} remain
external. The convergence consequence of the single-loop closed form, the
logarithmic round-count expression, and the capped cost-routing selection have
written derivations rather than separate Lean proofs.

Table~\ref{tab:lean} gives the detailed result-to-theorem mapping and coverage status.

\begingroup
  \footnotesize
  \setlength{\tabcolsep}{4pt}
  \begin{longtable}{>{\raggedright\arraybackslash}p{3.2cm}>{\raggedright\arraybackslash}p{9cm}>{\raggedright\arraybackslash}p{3.6cm}}
  \caption{Lean verification coverage. ``Full'' means the indicated statement is
  verified in Lean within the stated scope. Entries distinguish machine-checked
  statements, written consequences, and externally cited algorithmic guarantees.}
  \label{tab:lean}\\
    \toprule
    Result & Lean theorem & Status \\
    \midrule
    \endfirsthead
    \toprule
    Result & Lean theorem & Status \\
    \midrule
    \endhead
    \bottomrule
    \endfoot
    Lemma~\ref{lem:binary} & \lean{binary\_update} & Full (affine identity) \\
    Theorem~\ref{thm:single} & \lean{iter\_closed}, \lean{iter\_increment}, \lean{iter\_mono\_of\_le}, \lean{iter\_baseline\_gain}, \lean{helps\_all\_rounds\_iff\_valid\_rates} & Closed form and valid-rate baseline criterion verified; monotonicity under A3; convergence written \\
    Lemma~\ref{lem:convex} & \lean{loopMap\_ge} & Full \\
    Proposition~\ref{prop:stopping} & \lean{rounds\_under\_cost}, \lean{first\_nonpositive\_is\_optimal} & Discrete optimum verified; log formula written \\
    Proposition~\ref{prop:stopaccept} and its example & \lean{stopAcc\_eq}, \lean{stopAcc\_dist\_le}, \lean{stopAcc\_two\_term}, \lean{roots\_real}, \lean{stopAcc\_closed\_form}, \lean{stop\_break\_even}, \lean{stop\_helps\_persist}, \lean{stop\_hurts\_persist}, \lean{stop\_example} & Full (distinct-root formula) \\
    Theorem~\ref{thm:chain}(a)--(d) & \lean{run\_affine}, \lean{single\_loop\_gain}, \lean{chain\_composition}, \lean{downstream\_reversal} & Full \\
    Examples~\ref{ex:reversal}, \ref{ex:interference}, \ref{ex:mixture}; Proposition~\ref{prop:notsubmodular} & exact checks over $\mathbb{Q}$ & Full \\
    Theorem~\ref{thm:dag} & \lean{dag\_discrete}, \lean{dag\_discrete\_accuracy}, \lean{expect\_le}, \lean{looped\_kernel\_ge} & Full (binary outcomes) \\
    Example~\ref{ex:marginal} & \lean{marginal\_condition\_insufficient} & Full \\
    Corollary~\ref{cor:segment} & \lean{acyclic}, \lean{kernelOn\_readsOnly\_incoming}, \lean{retained\_outputs\_law}, \lean{contiguous\_segment\_loop\_nonharm} & Full (contiguous, single exit) \\
    Corollary~\ref{cor:stoploops} & \lean{stopAcc\_affine}, \lean{stopAcc\_mono}, \lean{stopAcc\_mem}, \lean{chain\_composition\_affine}, \lean{dag\_stop\_on\_accept\_budgets}, \lean{stop\_helps\_all\_budgets\_iff} & Full (node-specific budgets) \\
    Theorem~\ref{thm:mixture}(a), (c), (d) & \lean{mixture\_of\_loops\_monotone}, \lean{routing\_per\_type}, \lean{routing\_separable} & Full \\
    Theorem~\ref{thm:mixture}(b), general $m$ & \lean{mixture\_sign\_changes}, \lean{sharp\_expsum\_sign\_changes\_nondecreasing} & Full (zeros and equal bases) \\
    Remark~\ref{rem:cost-routing} & \lean{rounds\_under\_cost} & Discrete core verified; clipping and boundary cases written \\
    Corollary~\ref{cor:noisyrouting} & \lean{noisy\_routing}, \lean{noisy\_routing\_optimal} & Full \\
    Proposition~\ref{prop:pooled} & \lean{per\_type\_chain\_safe}, \lean{pooled\_check\_fails} & Full \\
    Theorem~\ref{thm:bias} & \lean{weighted\_cov\_identity}, \lean{pooled\_slope\_eq}, \lean{weighted\_chebyshev}, \lean{pooled\_slope\_ge}, \lean{pooled\_optimistic} & Full \\
    Proposition~\ref{prop:robust} & \lean{expect\_perturb}, \lean{actual\_expect\_perturb}, \lean{actual\_nonharm} & Full (uniform history bounds) \\
    Proposition~\ref{prop:interact} & \lean{run\_affine} & Full (formula) \\
    Theorem~\ref{thm:submodular} & \lean{chain\_rounds\_dr}, \lean{normalizedGain\_properties} & Full (structural result) \\
    Corollary~\ref{cor:cardinality} & \lean{greedy\_guarantee}, \lean{chain\_greedy\_constant\_guarantee} & Full (exact, unit cost, no caps) \\
    Other allocation algorithms & \citet{soma2015lattice} & External citation \\
    Theorem~\ref{thm:verifier} (odds form) & \lean{le\_xstar\_iff\_flow}, \lean{verifier\_break\_even}, \lean{verifier\_min\_accuracy}, \lean{required\_odds\_mono} & Full \\
    Proposition~\ref{prop:nodereq} & \lean{node\_requirement} & Full \\
    Theorem~\ref{thm:certificate} & \lean{certificate}, \lean{certificate\_union\_bound} & Full \\
    Theorem~\ref{prop:roc} & \lean{exists\_smallest\_maximizer}, \lean{smallestThreshold\_antitone}, \lean{smallestThreshold\_greedy\_optimal}, \lean{interior\_optimizer\_derivative} & Full (consistent selection) \\
  \end{longtable}
\endgroup
\section{Assessing the assumptions}
\label{app:assumptions}

Table~\ref{tab:assumptions} summarizes practical limitations of the assumptions
in Section~\ref{sec:model} and the checks needed before applying the guarantees.

\begin{table}[!htbp]
  \caption{Practical limitations of the model assumptions.}
  \label{tab:assumptions}
  \centering
  \small
  \begin{tabular}{p{5.2cm}p{4.9cm}p{5.3cm}}
    \toprule
    Assumption & How it fails & Response \\
    \midrule
    Every node is correct or wrong & ``Correct'' is unclear for a plan, a retrieved document or a draft & Define correct as sufficient for downstream success, judged against gold intermediate answers or a rubric; this labeling is the main practical cost \\
    A1, correctness sufficiency and stable mechanisms & Shared difficulty couples failures; verifier selection can change the kinds of wrong outputs seen downstream & State results per task type; compare downstream behavior on baseline and post-loop errors, and estimate kernels with independently labeled inputs (Section~\ref{sec:heterogeneity}) \\
    A2, constant loop rates & Unfixable tasks make a pooled fix rate fall over rounds; growing context can degrade later rounds & Per-type estimates; round-dependent rates (Theorem~\ref{thm:chain} still holds if every round passes its own check) \\
    A3, no oscillation & $pa+qb>1$ gives $\lambda<0$, allowing accuracy to oscillate & Check $pa+qb\le1$; do not apply results requiring A3 when it fails \\
    A4, monotone nodes & Fallback designs: a wrong-looking input triggers re-solving or escalation, so a wrong input can give better output & Measure the slope; do not place loops upstream of a negative-slope node (Theorem~\ref{thm:chain}(d)) \\
    \bottomrule
  \end{tabular}
\end{table}

\end{document}